\documentclass[10pt,letterpaper,twocolumn]{article}

\usepackage[margin=0.85in]{geometry}
\usepackage[T1]{fontenc}
\usepackage{lmodern}
\usepackage{microtype}
\usepackage{graphicx}
\graphicspath{{figs/}}
\usepackage{subfigure}
\usepackage{booktabs}
\usepackage{tcolorbox}
\usepackage{algorithm}
\usepackage{algorithmic}
\usepackage{amsmath,amssymb,amsthm,mathtools,mathrsfs}
\usepackage{xcolor}
\usepackage{enumitem}
\usepackage[numbers,sort&compress]{natbib}
\usepackage[hidelinks]{hyperref}

\allowdisplaybreaks
\newcommand{\bx}{\mathbf{x}}
\newcommand{\by}{\mathbf{y}}
\newcommand{\bz}{\mathbf{z}}

\newcommand{\hlem}[1]{#1}
\newcommand{\myparagraph}[1]{\vspace{.5mm}\noindent\textbf{#1}}

\theoremstyle{plain}
\newtheorem{thm}{Theorem}
\newtheorem{assumption}{Assumption}
\newtheorem{lem}{Lemma}
\newtheorem{rem}{Remark}
\newtheorem{dfn}{Definition}
\newtheorem{prop}{Proposition}

\title{The Power of Memory: Memory--Computation Tradeoffs in Semi-Amortized Parametric Optimization}
\author{%
  Shijie Pan\textsuperscript{1,*} \quad
  Zeyu Shen\textsuperscript{1,*} \quad
  Agustin Castellano\textsuperscript{1,2,*} \quad
  Enrique Mallada\textsuperscript{1}\\[4pt]
  \small \textsuperscript{1}Department of Electrical and Computer Engineering, Johns Hopkins University\\
  \small \textsuperscript{2}General Motors, Milford, MI, USA\\
  \small \texttt{\{span34, zshen39, acaste11, mallada\}@jhu.edu}\\[2pt]
  \small \textsuperscript{*}Equal contribution.}
\date{}

\begin{document}
\maketitle

\begin{abstract}
  Learning-enabled decision systems often use offline information to reduce online computation, yet the memory required to achieve a desired accuracy under a fixed online budget remains poorly understood.
We study this question through amortized parametric optimization, where previously solved instances are used to learn a predictor offline that warm-starts $K$ online projected-gradient steps. We consider both a nearest neighbor (NN)\footnote{In this work, NN denotes nearest neighbor rather than neural network.} predictor and arbitrary predictors. For smooth convex problems over a compact domain, we characterize the resulting memory--computation--accuracy tradeoff. For strongly convex objectives, we establish asymptotically tight bounds on the memory required for \(\varepsilon\)-accuracy. Under a \(\beta\)-growth condition (\(\beta>2\)), we obtain near-matching bounds and \hlem{identify a phase transition in the online budget beyond which only constant-order offline memory is needed to meet the prescribed accuracy.} Our results quantify the memory cost of acceleration and show that it is governed by the optimizer's convergence rate and \hlem{the objective's parametric sensitivity.} Experiments on parameterized ridge regression support the predicted tradeoffs. We also observe similar trends in larger-scale tasks, including MuJoCo control, IMDB age prediction, and wildfire spreading prediction, suggesting that the scaling behavior extends empirically beyond the convex problem class covered by our theory.
\end{abstract}

\section{Introduction}\label{section1}

Modern machine learning systems increasingly require solving optimization problems under strict latency constraints. 
Across many applications today, decisions must be produced in real time, often allowing only a small and fixed computational budget for solution refinement. 
Examples include amortized variational inference in latent-variable models \citep{kingma2014auto,rezende2014stochastic}, 
learned sparse coding and algorithm unrolling \citep{gregor2010learning}, 
policy and value function approximation in reinforcement learning \citep{sutton2018reinforcement}, 
and model predictive control and real-time trajectory optimization \citep{mayne2014model,jerez2014embedded}. 
A common pattern in these systems is to shift most of the computational burden to an offline phase, 
where a predictor $\mathcal{G}_\mathcal{D}$ is trained or constructed, and then used at test time to produce a fast approximate solution, 
often followed by a small number of refinement steps.

This paradigm is broadly referred to as \emph{amortized optimization} \citep{amos2022tutorial}. 
In this setting, past computation over a family of related problems is leveraged to accelerate the solution of future instances. 
Depending on the setting, the predictor may directly approximate the solution map $\bx^\star(\theta)$ (fully amortized), 
or provide an initialization that is refined by a small number $K$ of optimization steps (semi-amortized) \citep{kim2018semi,andrychowicz2016learning}. 
Despite strong empirical success, the theoretical understanding of amortized optimization remains limited. 
As emphasized in recent surveys \citep{amos2022tutorial,chen2022learningtooptimize}, existing analyses primarily focus on generalization or stability of the learned predictor, 
and do not directly address the role of computational constraints at inference time. 
In particular, there is currently no general theory that quantifies how much offline information is required to guarantee a prescribed level of accuracy under a fixed inference-time computation budget.

This paper takes a first step towards closing this gap by studying the memory--computation--accuracy tradeoff of amortized parametric optimization, focusing on the following question:
\begin{center}
\emph{With \(K\) online iterations, how much offline information ensures \(\varepsilon\)-accuracy for all instances?}
\end{center}
{This question is, in essence, the basic framing of semi-amortized optimization~\citep{amos2022tutorial}, and reduces to fully amortized optimization when $K=0$.}

To answer this question concretely, we adopt a fixed instantiation: a parametric family of convex problems, projected gradient descent (PGD) as the online refinement, and a suitable predictor that provides an approximate solution as a warm start.
Based on this semi-amortized optimization paradigm, we develop a theoretical framework that characterizes the \emph{memory--computation--accuracy tradeoff} in semi-amortized parametric convex optimization, identifying problem structure as the key determinant of how effectively memory substitutes for online computation.
\begin{table*}[htb]
\centering
\caption{Memory complexity $M_{\mathcal{F}}(K,\varepsilon)$ tradeoff under different function classes.}
\label{tab:complexity_summary}
\begin{tcolorbox}[hbox,left=0mm,right=0mm,top=0mm,bottom=0mm]
\centering
\begin{tabular}{lll}
\toprule
Function class & $\mathcal{O}(\,\cdot\,)$ upper bound & $\Omega(\,\cdot\,)$ lower bound \\
\midrule
$\mu$-strongly convex smooth
 & $\left(\dfrac{\rho^K}{\varepsilon}\right)^{\!d_\Theta}$
 & $\left(\dfrac{\rho^K}{\varepsilon}\right)^{\!d_\Theta}$ \\[6pt]
Convex smooth + $\beta$-growth ($\beta>2$)
 & $\left[\varepsilon^{-\frac{\beta-2}{\beta}}-\Omega(K)\right]_+^{\frac{\beta\, d_\Theta}{\beta-2}}\bigvee 1$
 & $\left[\varepsilon^{-\frac{\beta-2}{\beta}}-\mathcal{O}(K)\right]_+^{\frac{d_\Theta}{\beta-2}}$ \\
\bottomrule
\end{tabular}
\end{tcolorbox}
\end{table*}

\myparagraph{Paper contributions.} Concretely, our work provides the following contributions:
\begin{itemize}
    \item \textit{Theoretical framework.} We formalize the tradeoff through two dual resource quantities: $M_{\mathcal{F}}(K,\varepsilon)$, the minimum memory required to guarantee $\varepsilon$-accuracy uniformly over the parameter space for all functions in $\mathcal{F}$ after $K$ PGD steps; and $M_{\alpha,\mathcal{F}}(K)$, the minimum memory required to achieve a prescribed acceleration $\alpha$ over the unaided online optimizer uniformly. Together, $M_{\mathcal{F}}(K,\varepsilon)$ and $M_{\alpha,\mathcal{F}}(K)$ formalize the \emph{memory cost of acceleration}---a quantitative assessment of the effectiveness of semi-amortized optimization.
    
\item \textit{Strongly convex regime (Theorem~\ref{thm1}; Corollary ~\ref{coro1})}
For $\mu$-strongly convex smooth objectives, we show that an NN predictor achieves an upper bound on $M_{\mathcal{F}}(K,\varepsilon)$ that asymptotically matches a lower bound valid for any predictor (first row of Table~\ref{tab:complexity_summary}). The corresponding bound on $M_{\alpha,\mathcal{F}}(K)$ reveals a striking finding: even modest speedups over the already-linearly-convergent baseline require memory that grows \emph{exponentially} in $K$. Thus, linearly-convergent methods are intrinsically hard to accelerate further with memory.
    
    \item \textit{$\beta$-growth regime (Theorem~\ref{thm2}; Corollary \ref{coro3})}
   For smooth convex objectives satisfying a $\beta$-growth condition with $\beta>2$, we establish near-matching upper and lower bounds, with an exponent gap of a factor of $\beta$ (second row of Table~\ref{tab:complexity_summary}). The upper bound applies to general Lipschitz predictors and includes a constant-order memory floor; its order is also achieved by the NN predictor. \hlem{The upper and lower bounds identify a phase transition in the online budget $K$, with matching threshold scaling in $\varepsilon$ up to problem-dependent constants. For sufficiently large $K$, only constant order memory is needed to meet the prescribed accuracy.}

    \item \textit{Insights and empirical validation.} Experiments on parameterized Tikhonov regression support the theory in three concrete ways: (i) the observed memory--accuracy curves in both the strongly convex and $\beta$-growth regimes agree with the bounds in Theorems~\ref{thm1} and~\ref{thm2}, including the predicted phase-transition thresholds; (ii) the observed dependence on the convergence rate and the effect of amortization agree with the theoretical predictions; and (iii) the empirical dimension scaling exponents are consistent with those predicted by Theorems~\ref{thm1} and~\ref{thm2}.

    We further conduct large-scale experiments on two continuous-control tasks, \texttt{Pendulum-v1} \citep{towers2024gymnasium} and \texttt{HalfCheetah-v5} \citep{towers2024gymnasium,todorov2012mujoco}, and two computer-vision tasks, IMDB age prediction \citep{rothe2018deep} and wildfire spreading prediction \citep{cheng2026wildfire}. Although these tasks lie outside our theoretical scope, the experiments exhibit similar trends, suggesting that the predicted scaling behavior extends beyond convex settings.
\end{itemize}

This paper is organized as follows. Section~\ref{relwork} reviews related literature. Section \ref{problemsetup} formalizes the parametric problem and the offline--online hybrid regime. Section~\ref{abserrresult} establishes our main bounds on $M_\mathcal{F}(K,\varepsilon)$ for $\mu$-strongly convex (Theorem~\ref{thm1}) and $\beta$-growth (Theorem~\ref{thm2}) objectives. Section \ref{accel} reinterprets these bounds through the memory cost of acceleration; %
Section~\ref{experiment} validates the predictions on several numerical examples, and Section \ref{conclusions} concludes.

\section{Related Literature}\label{relwork}
Our work sits at the intersection of three lines of research. We organize the discussion accordingly and clarify how each relates to the memory--accuracy--computation tradeoff studied here.

\myparagraph{Amortized optimization and learning to optimize.} Amortized optimization \citep{amos2022tutorial} and learning to optimize \citep{chen2022learningtooptimize} use machine learning to predict the solutions of repeatedly-encountered parametric optimization problems, exploiting shared structure across instances. The model can be \emph{fully amortized}, directly mapping a problem to its solution---as in variational autoencoders \citep{kingma2014auto,rezende2014stochastic}, sparse coding via algorithm unrolling \citep{gregor2010learning}, differentiable optimization layers \citep{amos2017optnet,agrawal2019differentiable}, and policy networks for control and reinforcement learning \citep{sutton2018reinforcement}---or \emph{semi-amortized}, providing an initialization that is refined by a small number of optimization steps \citep{kim2018semi,andrychowicz2016learning,venkataraman2021neural}. This literature is dominated by methodology and empirical results; theoretical analyses primarily address generalization or stability of the learned model, and the open problem of complexity-style guarantees for the underlying resource tradeoff is acknowledged in recent surveys \citep{amos2022tutorial,chen2022learningtooptimize}. Our work contributes to this gap by characterizing the memory--computation--accuracy tradeoff intrinsic to the problem class, independently of which predictor instantiates it.

\myparagraph{Predictor--refinement methods: warm-starting and meta-learning.} The methodologically closest neighbours adopt the same predictor-then-refine template that we study. For convex programming, learned warm starts have been investigated for QPs and MIQPs through dual-variable initialization \citep{sugishita2024use}, binary-variable fixing \citep{xavier2021learning,bertsimas2022online}, branch-and-bound seeding \citep{marcucci2020warm}, and active-set prediction with neural and graph networks \citep{klauvco2019machine,schmidtobreick2025warm,arnstrom2021semi}. In model predictive control, warm-starts predict primal solutions used directly without further refinement \citep{zhang2019safe,hertneck2018learning,tokmak2025automatic}. Most relevant to our setting, \citep{sambharya2023end,sambharya2024learning} cast the optimization process as a fixed-point iteration and learn warm-start initializations end-to-end, providing generalization bounds on a fixed number of online iterations. A complementary thread in gradient-based meta-learning---initiated by \citep{finn2017model} and extended through clustering \citep{vuorio2019multimodal,peng2023clustered}, kernel \citep{wang2020structured}, hypernetwork \citep{zhao2020meta}, Bayesian \citep{finn2018probabilistic}, and direct-prediction \citep{requeima2019fast} variants---learns shared task representations enabling rapid fine-tuning. Our contribution is methodologically and analytically orthogonal: rather than studying generalization of a learned predictor across training tasks, we ask the inverse, resource-allocation question---how many stored solutions are required at inference time to guarantee $\varepsilon$-accuracy under a $K$-iteration budget---\hlem{and establish upper and lower bounds on $M_\mathcal{F}(K,\varepsilon)$ that match in the strongly convex regime. The lower bounds apply to any predictor of the form considered.}

\myparagraph{Theoretical perspectives on offline data and online computation.} A separate theoretical tradition asks how offline information can accelerate online computation in a complexity-theoretic sense. Algorithms with predictions \citep{mitzenmacher2020algorithms,lykouris2018competitive,purohit2018improving} augment classical online algorithms with a learned signal whose error gracefully degrades the competitive ratio; subsequent work studies how to learn these predictions themselves \citep{khodak2022learningpredictions}. Data-driven algorithm design \citep{gupta2020data,balcan2020data} characterizes the sample complexity of selecting algorithm parameters from a distribution of problem instances. Our work shares this complexity-theoretic spirit but transports it to a different setting: continuous parametric convex optimization, where the offline resource is a memory of stored solutions rather than predictions of future requests, and the online resource is a bounded number of optimization iterations rather than an arrival sequence. \hlem{To our knowledge, no prior work in this tradition provides matching memory bounds for strongly convex parametric optimization under a fixed online iteration budget.}

Across all three lines, the basic question---\emph{given an online budget of $K$ iterations, how much offline information is required to guarantee $\varepsilon$-accuracy over the parameter space?}---\hlem{has not been answered with matching upper and lower bounds for strongly convex parametric optimization.} Characterizing this tradeoff, and identifying the two structural inputs (convergence rate and \hlem{the objective's parametric sensitivity}) that determine it, is the contribution of the present paper.

\section{Problem Setup}
\label{problemsetup}

\subsection{Parameterized Convex Optimization Problem}

We consider a parameterized convex optimization problem of the form
\begin{align}
f^\star(\theta) := \min_{\bx \in \mathcal{X}} \, f(\bx; \theta),
\label{cpp}
\end{align}
where $\theta \in \Theta$ denotes a parameter that specifies a member of a family of convex optimization problems, $\bx \in \mathcal{X}$ is the decision variable, and $f^\star(\theta)$ denotes the optimal value associated with parameter $\theta$. We denote by
\[
\bx^\star(\theta) \in \arg\min_{\bx \in \mathcal{X}} f(\bx;\theta)
\]
an optimal solution of \eqref{cpp}. Throughout the paper, we study how the optimizer and optimal value vary as a function of the parameter $\theta$.

We collect the standing conditions on \eqref{cpp} into the following problem class.

\begin{dfn}[Problem class]\label{def:problem-class}
Fix dimensions $d_{\mathcal{X}},d_\Theta\in\mathbb{N}$ with $d_{\mathcal{X}}\gg d_\Theta$, a norm $\|\cdot\|$, and constants $R_{\mathcal{X}},R_\Theta,L_\Theta,L_{f,1},L_{f,2}>0$. Let $\mathcal{F}$ denote the class of triples $(\mathcal{X},\Theta,f)$ such that:
\begin{enumerate}
    \item\label{pc:convexity} $f:\mathcal{X}\times\Theta\to\mathbb{R}$, and $f(\,\cdot\,;\theta)$ is convex on $\mathcal{X}$ for every $\theta\in\Theta$;
    \item\label{pc:geometry} $\mathcal{X}\subset\mathbb{R}^{d_{\mathcal{X}}}$ is compact, convex, has positive Lebesgue measure, and has radius $R_{\mathcal{X}}$ under $\|\cdot\|$, while $\Theta\subset\mathbb{R}^{d_\Theta}$ is compact, has nonempty interior, satisfies $\Theta=\overline{\Theta^\circ}$, and has radius $R_\Theta$ under the same norm; moreover, $(\Theta^\circ)^c$ has positive reach;
    \item\label{pc:regularity} for every fixed $\bx\in\mathcal{X}$, $f(\bx;\,\cdot\,)$ is $L_\Theta$-Lipschitz on $\Theta$ under $\|\cdot\|$; for every fixed $\theta\in\Theta$, $f(\,\cdot\,;\theta)$ is $L_{f,1}$-Lipschitz on $\mathcal{X}$ under $\|\cdot\|$ and $L_{f,2}$-smooth under $\|\cdot\|_2$;
    \item\label{pc:fixed-feasible-set} the feasible set is $\mathcal{X}$ for every $\theta\in\Theta$.
\end{enumerate}
\end{dfn}

\myparagraph{Discussion of the problem class.}
The four conditions in Definition~\ref{def:problem-class} describe the problem class for all later technical results. Convexity in Condition~\ref{pc:convexity} is invoked only in deriving the convergence rate of the online optimizer; since our meta proof framework treats this rate as a black-box input, the analysis extends to non-convex settings whenever a comparable rate is available. The compactness of the parameter space in Condition~\ref{pc:geometry} is critical for the memory bounds: the parameter dimension $d_\Theta$ controls the exponent of $M_\mathcal{F}(K,\varepsilon)$, while the radius $R_\Theta$ enters the prefactor through a covering of $\Theta$. For uniform random sampling, $\Theta=\overline{\Theta^\circ}$ excludes isolated points, while positive reach rules out cusps and arbitrarily thin regions; together they ensure that i.i.d.\ samples cover $\Theta$ with high probability; see Definition~\ref{def:reach} and Appendix~\ref{appendixA}. The Lipschitz and smoothness requirements in Condition~\ref{pc:regularity} are standard in the amortized optimization literature \citep{amos2022tutorial}; in particular, $L_{f,2}$ is defined with respect to $\|\cdot\|_2$, consistent with the standard definition of smoothness. Condition~\ref{pc:fixed-feasible-set} fixes the feasible set across parameters for concreteness; extending the analysis to parameter-dependent constraints is left for future work.

\subsection{Semi-amortized optimization framework}
\begin{figure}[!t]
    \centering
    \includegraphics[width=\linewidth]{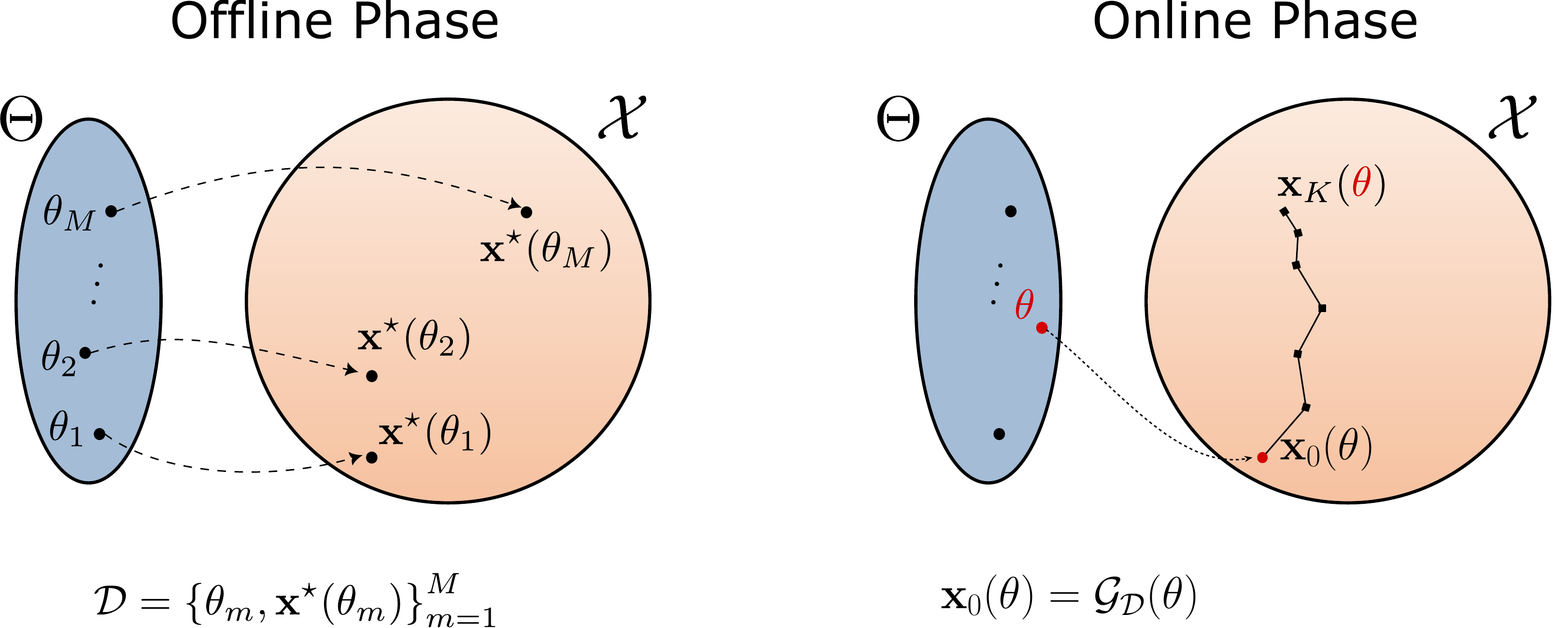}
    \caption{An overview of our framework. \emph{Left}: During the offline phase, we sample parameters $\{\theta_m\}_{m=1}^M$ and store their optimal solutions in the dataset $\mathcal{D}$. \emph{Right}: Given a test parameter $\theta$, the online phase warm starts at $\bx_0(\theta)=\mathcal{G}_{\mathcal D}(\theta)$. This is followed by $K$ steps of projected gradient descent.}
    \label{fig:framework-overview}
\end{figure}

Given the parameterized convex optimization problem in \eqref{cpp}, our goal is to design an offline--online hybrid strategy in the semi-amortized framework that achieves an $\varepsilon$-optimal solution within at most $K$ online refinement steps. The strategy is composed of two phases, illustrated in Figure~\ref{fig:framework-overview}. At each phase, the strategy has access to an oracle that provides a different type of information about \eqref{cpp}.
\begin{itemize}\vspace{-1ex}
    \item \textit{Offline oracle:} Given a parameter $\theta \in \Theta$, output an optimal solution $\bx^\star(\theta)$ of \eqref{cpp}.
    \item \textit{Online oracle:} Given a decision variable $\bx \in \mathcal{X}$ and a parameter $\theta \in \Theta$, output the gradient $\nabla_\bx f(\bx;\theta)$.\vspace{-1ex}
\end{itemize}
\myparagraph{Offline phase.} A finite point set $\Theta_M = \{\theta_m\}_{m=1}^M \subset \Theta$ is sampled in the parameter space. For each $\theta_m \in \Theta_M$, a single offline-oracle call returns the optimal solution $\bx^\star(\theta_m)$, yielding the dataset $\mathcal{D}=\{(\theta_m,\bx^\star(\theta_m))\}_{m=1}^M$ of $M$ stored solutions (memory). Then, we learn a predictor
$\mathcal{G}_{\mathcal{D}}:\Theta\to\mathcal{X},\, \mathcal{G}_{\mathcal{D}}\in\mathscr{G}$ from $\mathcal{D}$:
{\fontsize{10pt}{11pt}\selectfont{\begin{align}\label{1NN}
\mathcal{G}_{\mathcal{D}}\in\arg\min_{\mathcal{G}\in\mathscr{G}}\sup_{m\in[M]}\|f(\mathcal{G}(\theta_m);\theta_m)-f^\star(\theta_m)\|.
\end{align}}}
$\mathscr{G}$ defines the function class of the warm-start predictor. When $\mathscr{G}$ contains the NN predictor, then \eqref{1NN} is trivially satisfied by the NN predictor itself.

\myparagraph{Online phase.} Given a test parameter $\theta \in \Theta$, the predictor returns a warm start $\bx_0(\theta) := \mathcal{G}_\mathcal{D}(\theta)$ retrieved from $\mathcal{D}$. Starting from $\bx_0(\theta)$, we run $K$ steps of projected gradient descent (PGD) \citep[Section~1.4.3]{beck2010gradient}:
{\fontsize{9.5pt}{11pt}\selectfont{\begin{align}\label{pgd}
\bx_{k+1}(\theta)=\Pi_{\mathcal{X}}\!\left(\bx_k(\theta)-\eta \nabla_{\bx} f(\bx_k(\theta);\theta)\right),\, k=0,\ldots,K-1,
\end{align}}}
where the constant stepsize is $\eta=L_{f,2}^{-1}$, for a total of $K$ online oracle calls.

\myparagraph{Ultimate goal.}~The ultimate goal of the hybrid strategy is thus to guarantee, for all $\theta\in\Theta$, an $\varepsilon$-optimal solution within at most $K$ online oracle calls:
\begin{align}\label{epsilonoptimal}
\min_{k\in[K]\cup\{0\}} f(\bx_k(\theta);\theta) - f(\bx^\star(\theta);\theta) \le \varepsilon.
\end{align}
The detailed implementation of the strategy is described in Algorithm \ref{alg:data_collector} and Algorithm \ref{alg:data_collector1}.
\begin{figure*}[!h]\vspace{0ex}
\centering
\small
\begin{minipage}[t]{0.48\linewidth}
\begin{algorithm}[H]
\caption{Offline uniform grid sampler}
\label{alg:data_collector}
\begin{tcolorbox}[left=0mm,right=0mm,top=0mm,bottom=0mm]{
\begin{algorithmic}
\REQUIRE Sampling budget $M$.
\STATE \textbf{Initialize:} $\mathcal{D}=\emptyset$.
\STATE Uniform grid $\Theta_{M,\mathrm{Uni}} \subset \Theta$ with $M$ points.
\FOR{$m=1,\ldots,M$}
    \STATE Sample at grid point $\theta_m \in \Theta_{M,\mathrm{Uni}}$.
    \STATE Solve $\bx^\star(\theta_m)\in\arg\min_{\bx\in\mathcal{X}}f(\bx;\theta_m)$.
    \STATE Add $(\theta_m,\bx^\star(\theta_m))$ to $\mathcal{D}$.
\ENDFOR
\STATE \textbf{Output:} A predictor $\mathcal{G}_{\mathcal D}:\Theta\to\mathcal X$ constructed from $\mathcal D$.
\end{algorithmic}}
\end{tcolorbox}
\end{algorithm}
\end{minipage}
\hfill
\begin{minipage}[t]{0.48\linewidth}
\begin{algorithm}[H]
\caption{Online refinement algorithm}
\label{alg:data_collector1}
\begin{tcolorbox}[left=0mm,right=0mm,top=0mm,bottom=0mm]{
{\fontsize{9.5}{13.2}\selectfont{\begin{algorithmic}
\REQUIRE Online budget $K$, predictor $\mathcal{G}_{\mathcal D}$.
\STATE \textbf{Input:} $\theta\in\Theta$. $\mathcal{T}=\emptyset$.
\STATE Take $\bx_0\gets \mathcal{G}_{\mathcal D}(\theta)$; append $(\bx_{0},f(\bx_{0};\theta))$ to $\mathcal{T}$.
\FOR{$k=0,\ldots,K-1$}
    \STATE $\bx_{k+1}\gets\Pi_{\mathcal{X}}(\bx_k-L_{f,2}^{-1}\nabla_\bx f(\bx_k;\theta))$.
    \STATE Append $(\bx_{k+1},f(\bx_{k+1};\theta))$ to $\mathcal{T}$.
\ENDFOR
\STATE  $\bx^{\star\star}\gets\arg\min_{(\bx_{k},f(\bx_{k};\theta))\in\mathcal{T}}f(\bx_{k};\theta)$.
\STATE \textbf{Output:} $\bx^{\star\star}$.
\end{algorithmic}}}}
\end{tcolorbox}
\end{algorithm}
\end{minipage}
\end{figure*}
Next, we formalize this requirement, and the resulting minimal memory, as follows.
\begin{dfn}[$(K,\varepsilon,\mathcal F)$-$\Theta$-net]\label{def:net}
For a problem class $\mathcal{F}$, a point set $\Theta_M \subset \Theta$ is a $(K,\varepsilon,\mathcal F)$-$\Theta$-net if there exists a warm-start predictor $\mathcal{G}_\mathcal{D}\in\mathscr{G}$ built from $\Theta_M$ that guarantees~\eqref{epsilonoptimal} for every instance $(\mathcal X,\Theta,f)\in\mathcal F$ and every $\theta\in\Theta$: an $\varepsilon$-optimal solution is obtained within at most $K$ online refinement steps.
\end{dfn}
A $(K,\varepsilon,\mathcal F)$-$\Theta$-net is a set of parameter samples
that supports the guarantee in \eqref{epsilonoptimal}.
For example, an NN predictor based on a
sufficiently fine cover of $\Theta$ satisfies this definition.
The minimum cardinality of such a net therefore provides
a natural measure of memory.
\begin{dfn}[Memory complexity $M_\mathcal{F}(K,\varepsilon)$]\label{def:memory}
For a problem class $\mathcal{F}$, the \emph{memory complexity} at an online budget $K$ and accuracy $\varepsilon$ is the smallest number of stored solutions required to form a $(K,\varepsilon,\mathcal F)$-$\Theta$-net:
{\small{\[
M_{\mathcal F}(K,\varepsilon):=\min\bigl\{M:\exists\Theta_M \subset \Theta \text{ that is a } (K,\varepsilon,\mathcal F)\text{-}\Theta\text{-net}\bigr\}.
\]}}
\end{dfn}
\begin{rem}[Random vs.\ grid sampling]
Under Condition~\ref{pc:geometry}, uniform random sampling can replace grid sampling in Algorithm~\ref{alg:data_collector}, preserving the memory--accuracy guarantees up to logarithmic factors (Appendix~\ref{appendixA}). 
Uniform random sampling is more applicable since it requires no explicit knowledge of the shape of $\Theta$.
\end{rem}

\section{Main results: memory--accuracy--computation tradeoff}\label{abserrresult}
In this section, we establish upper and lower bounds on the memory complexity $M_\mathcal{F}(K,\varepsilon)$ as a function of the online refinement budget $K$ and prescribed error tolerance $\varepsilon$, under different structural assumptions on the function class $\mathcal{F}$. Section~\ref{sec:strongly-convex} deals with the case of $f$ being strongly convex, while Section~\ref{gconvex} deals with functions $f$ satisfying the $\beta$-growth condition. Finally, we show in Section~\ref{accel} how these bounds can be equivalently expressed through the dual quantity $M_{\alpha,\mathcal{F}}(K)$, the memory cost of achieving a prescribed acceleration $\alpha$ over the unaided online optimizer.

\subsection{Strongly convex case} \label{sec:strongly-convex}
We first consider the strongly convex regime, which serves as our baseline.
\begin{assumption}\label{a6}
The function class $(\mathcal{X},\Theta,f)\in\mathcal{F}_\mu$ is $\mu$-strongly convex, i.e. $\forall\,\bx_1,\bx_2 \in \mathcal{X}$ and $\forall\theta \in \Theta$,
\[
f(\bx_1;\theta) \ge f(\bx_2;\theta) + \nabla_{\bx} f(\bx_2;\theta)^{\!\top}(\bx_1 - \bx_2) + \tfrac{\mu}{2}\|\bx_1 - \bx_2\|_2^2.
\]
\end{assumption}
Under Assumption~\ref{a6}, PGD converges linearly at rate $\rho := (1 - L_{f,2}^{-1}\mu)^2$. The following theorem (proved in Appendix~\ref{appendix1}) characterizes how much offline memory is required to guarantee $\varepsilon$-accuracy under a $K$-step online budget. This result shows that the NN predictor is optimal in memory-complexity order for the strongly convex case.
\begin{thm}\label{thm1}
Given a problem class $\mathcal{F}_\mu$ satisfying Assumption~\ref{a6}, an online refinement budget of $K$ PGD steps, and an accuracy target $\varepsilon>0$, the memory complexity $M_{\mathcal{F}_\mu}(K,\varepsilon)$ admits asymptotically tight bounds:
\[
 M_{\mathcal{F}_\mu}(K,\varepsilon) \;=\;
\Theta\!\left(\!\left(R_{\Theta}L_\Theta\,\tfrac{\rho^{K}}{\varepsilon}\right)^{\!d_\Theta}\right),
\]
with $\rho := \left(1 - {\mu}/{L_{f,2}}\right)^2$. 
The tight order is attained by the NN \hlem{warm-start} predictor using Algorithm~\ref{alg:data_collector}, provided $\mathscr{G}$ includes NN predictors.
\end{thm}

\myparagraph{Drivers of memory complexity.}
The bound makes three structural quantities explicit: the accuracy $\varepsilon$, the convergence rate $\rho$ (entering as $\rho^K$, the per-step contraction PGD already provides), and the parameter variation $L_\Theta R_\Theta$ (how much the value of $f(\bx,\theta)$ varies across $\Theta$). All three enter inside the $d_\Theta$-th power. Crucially, the decision dimension $d_\mathcal{X}$ does \emph{not} appear---memory scales with the parameter manifold, not with the ambient solution space, which is what makes amortization viable in the $d_\mathcal{X} \gg d_\Theta$ regime of Definition~\ref{def:problem-class}.

\myparagraph{Phase transition.}
\hlem{With $L_\Theta R_\Theta = \Theta(1)$, the memory bound reaches constant order when $K$ is of order $\log(1/\varepsilon)/\log(1/\rho)$. For sufficiently large $K$, PGD alone reaches $\varepsilon$-accuracy, so offline memory is no longer needed to meet the prescribed accuracy.}

\subsection{Convex with $\beta$-growth case}\label{gconvex}
In order to characterize the memory complexity in \hlem{settings} where PGD lacks linear convergence, we now consider a broader class of convex problems satisfying a $\beta$-growth condition.
\begin{assumption}[$\beta$-growth, \cite{xu2017stochastic}]\label{a7}
The function class $(\mathcal{X},\Theta,f)\in\mathcal{F}_\beta$
satisfies the $\beta$-growth condition, i.e.,
there exists $\Phi(\beta)>0$, independent of $\theta$, such that
$\forall\,\bx\in\mathcal{X}$ and $\forall \theta\in\Theta$,
\[
f(\bx;\theta)-f^\star(\theta)
\ge
\Phi(\beta)\,\mathrm{dist}_2^\beta\!\left(
\bx,\arg\min_{\by\in\mathcal{X}} f(\by;\theta)
\right).
\]
\end{assumption}
\myparagraph{Convergence rates under $\beta$-growth.}
The exponent $\beta$ controls how the objective behaves near its minimizer and, consequently, the convergence rate of PGD. Classical results \citep{li2018calculus,frankel2015splitting} distinguish three regimes: PGD converges in finitely many steps when $\beta=1$, linearly when $\beta\in(1,2]$, and only sublinearly when $\beta>2$. The strongly convex case treated in Theorem~\ref{thm1} corresponds to $\beta = 2$ and lies within the linear regime. 

We focus on the sublinear regime $\beta>2$, which lies outside the scope of Theorem~\ref{thm1} and exhibits a qualitatively different memory--computation tradeoff.

\begin{thm}[Memory complexity under $\beta$-growth]\label{thm2}
Let $\mathcal{F}_\beta$ be a problem class satisfying
Assumption~\ref{a7} with $\beta>2$. 
For the upper bound, suppose $\mathcal G_{\mathcal D}$ is $L_{\mathcal G}$-Lipschitz in $\theta$ and its training error is sufficiently small. For the lower bound, additionally assume
$0<\Phi(\beta)\le\bar{\Phi}(\beta)$, where
{\small{\[\bar{\Phi}(\beta):=\min\left\{\frac{L_{f,2}}{2\beta(\beta-1)(R_\mathcal{X}+R_\Theta)^{\beta-2}},\frac{L_{f,1}}{\beta (R_\mathcal{X}+R_\Theta)^{\beta-1}}\right\}.\]}}
Then the memory complexity satisfies the following upper
and lower bounds:
\begin{align*}
M_{\mathcal{F}_\beta}(K,\varepsilon)&\le
\mathcal{O}\!\left(\!(L_\Theta R_\Theta)^{d_\Theta}\,
\bigl[\,\varepsilon^{-\frac{\beta-2}{\beta}} \!- \Omega(K)\,\bigr]_+^{\frac{\beta d_\Theta}{\beta-2}}\bigvee1\right)\\
M_{\mathcal{F}_\beta}(K,\varepsilon)&\ge
\Omega\!\left(\!(L_\Theta R_\Theta)^{{d_\Theta}}
\bigl[\,\varepsilon^{-\frac{\beta-2}{\beta}} \!- \mathcal{O}(K)\,\bigr]_+^{\frac{d_\Theta}{\beta-2}}\right),
\end{align*}
where $[\cdot]_+:=\max\{0,\cdot\}$.
\end{thm}
\myparagraph{Matching upper bounds.}
Although the NN predictor is generally not Lipschitz, it achieves the same sample-complexity order as the upper bound described in Theorem \ref{thm2} for Lipschitz warm-start predictors with controlled maximum training error in \eqref{1NN}.

\myparagraph{Parameter restrictions.}
The restriction $\Phi(\beta)\le\bar{\Phi}(\beta)$ ensures that the fixed-coefficient hard objectives satisfy both smoothness and Lipschitz regularity. The lower bound is witnessed by objectives with growth coefficient $\bar{\Phi}(\beta)$, which also satisfy Assumption~\ref{a7} for every smaller prescribed $\Phi(\beta)$.

\myparagraph{Phase transition in $K$.}
\hlem{The upper-bound bracket $[\,\cdot\,]_+$ vanishes once $K$ exceeds a threshold of order $\varepsilon^{-(\beta-2)/\beta}$. At this scale, PGD alone can reach $\varepsilon$-accuracy, consistently with its rate $\mathcal{O}(K^{-\beta/(\beta-2)})$ under $\beta$-growth \citep{li2018calculus}. Constant order of offline memory is then needed to meet the prescribed accuracy within the online budget.}

\myparagraph{Comparison with the strongly convex case.}
The upper and lower bounds in Theorem~\ref{thm2} differ by a factor of $\beta$ in the exponent --- $\beta d_\Theta/(\beta-2)$ in the upper bound versus $d_\Theta/(\beta-2)$ in the lower. %
Away from this boundary the contrast is stark: under strong convexity, memory must grow \emph{exponentially} in $K$ to extract any further acceleration over PGD's already-fast linear baseline; under $\beta$-growth, polynomial growth suffices, since the sublinear baseline leaves more room for memory to help. Section~\ref{accel} formalizes this contrast through the memory cost of acceleration $M_{\alpha,\mathcal{F}}(K)$.

\myparagraph{Convex smooth extension.}
Without any growth condition, an upper bound on $M_\mathcal{F}(K,\varepsilon)$ analogous to Theorem~\ref{thm2} and a nonmatching information-theoretic lower bound hold (Theorem~\ref{thm3}, Appendix~\ref{appendix2}); closing the gap remains open. The local $\beta$-growth case, where Assumption~\ref{a7} holds only in a neighborhood of $\bx^\star(\theta)$, is also subsumed provided iterates remain in the region.

\subsection{Memory-based acceleration analysis}\label{accel}
We now reinterpret Theorems~\ref{thm1} and \ref{thm2} through a dual lens: rather than fixing accuracy $\varepsilon$ and characterizing the memory $M_\mathcal{F}(K,\varepsilon)$ required, we fix an \emph{acceleration factor} $\alpha \in (0,1)$ and characterize the memory $M_{\alpha,\mathcal{F}}(K)$ needed to drive PGD beyond its native convergence rate. Smaller $\alpha$ corresponds to a more aggressive target. The quantity $M_{\alpha,\mathcal{F}}(K)$ is the \emph{memory cost of acceleration}: how much offline memory must be invested to obtain a prescribed speedup over the unaided online optimizer.

\myparagraph{Strongly convex case.}
Under the conditions of Theorem~\ref{thm1}, PGD converges at rate $\rho^K$. The acceleration factor $\alpha$ multiplies this rate to yield a more aggressive target $\mathcal{O}\bigl((\alpha\rho)^K\bigr)$, and Theorem~\ref{thm1} specializes to:

\newtheorem{coro}{Corollary}
\begin{coro}[Acceleration:  strongly convex case]\label{coro1}
Under the conditions of Theorem~\ref{thm1}, to achieve a convergence rate $\mathcal{O}\bigl((\alpha\rho)^K\bigr)$ with $\alpha\in(0,1)$, it suffices that
\[
M_{\alpha,\mathcal{F}_\mu}(K) \;=\; \mathcal{O}\!\left(\!\left(R_\Theta L_\Theta\,(1/\alpha)^K\right)^{\!d_\Theta}\right).
\]
\end{coro}

\myparagraph{Convex with $\beta$-growth case.}
Under the conditions of Theorem~\ref{thm2} with $\beta > 2$, PGD's native rate is $\mathcal{O}\bigl(K^{-\beta/(\beta-2)}\bigr)$. Here the acceleration factor $\alpha$ divides the polynomial exponent, yielding the more aggressive target $\mathcal{O}\bigl(K^{-\beta/[\alpha(\beta-2)]}\bigr)$, and Theorem~\ref{thm2} specializes to:
\begin{coro}[Acceleration in the $\beta$-growth case]\label{coro3}
Under the conditions of Theorem~\ref{thm2} with $\beta > 2$, to achieve a target convergence rate $\mathcal{O}\bigl(K^{-\beta/[\alpha(\beta-2)]}\bigr)$ with $\alpha\in(0,1)$, it suffices that
\begin{equation*}
 M_{\alpha,\mathcal F_\beta}(K)
\le \mathcal O\!\left(
\left(R_\Theta L_\Theta K^{\frac{\beta}{\alpha(\beta-2)}}\right)^{d_\Theta}
\right).
\end{equation*}
\end{coro}
The proofs of Corollaries~\ref{coro1} and \ref{coro3} appear in Appendices~\ref{pfcoro1} and \ref{pfcoro3}.

\myparagraph{Memory cost of acceleration.}
The two corollaries reveal a sharp asymmetry in how the memory cost of acceleration scales with $K$. In the strongly convex case, $M_{\alpha,\mathcal{F}_\mu}(K)$ grows \emph{exponentially} in $K$: accelerating an already-fast linearly convergent method demands an exponential investment in offline memory. In the $\beta$-growth case, $M_{\alpha,\mathcal{F}_\beta}(K)$ grows only \emph{polynomially} in $K$: slower online baselines leave more room for offline memory to help.

\myparagraph{Limit $\beta \to 2^+$.}
\hlem{For each fixed $\beta>2$, Corollary~\ref{coro3} gives a polynomial sufficient-memory bound in $K$. Its exponent $\beta d_\Theta/[\alpha(\beta-2)]$ diverges as $\beta\to2^+$, making the bound increasingly steep in $K$. The exponential memory bound for strongly convex objectives is given separately in Corollary~\ref{coro1}.}

\smallskip\noindent
Together, the two corollaries reveal a substitution principle:
\begin{center}
\textbf{\textit{Amortization helps most where online computation is expensive.}}
\end{center}
When PGD is slow, memory provides polynomial savings; when fast, those savings come at exponential memory cost.

\newif\ifincludenn
\includennfalse %

\section{Numerical experiments}\label{experiment}
We evaluate the scaling laws of semi-amortized optimization in complementary settings: Tikhonov-regularized regression, where the structural drivers admit closed-form expressions; Soft Actor-Critic (SAC) deep reinforcement learning; and two meta-learning tasks involving real-world vision tasks---IMDB age prediction \citep{rothe2018deep} and wildfire spread prediction \citep{cheng2026wildfire}---to examine their empirical applicability beyond the theoretical setting and their ability to accelerate adaptation.

\myparagraph{Tikhonov regression.} We validate the framework on a controlled testbed: parametric Tikhonov-regularized regression with $\beta\in\{2,4,6\}$,
\begin{equation}\label{Tihaov}
\min_{\bx\in\mathcal{X}} \;
\frac{1}{\beta}\|A\bx-\theta\|_2^\beta+\frac{\lambda}{\beta}\|\bx\|_2^\beta,
\end{equation}
where every structural driver admits closed-form expressions, allowing a direct empirical check of the predicted memory--computation tradeoff in both the strongly convex (Theorem~\ref{thm1}) and $\beta$-growth (Theorem~\ref{thm2}) regimes.
This example is the only one that falls within the problem class defined in Definition \ref{def:problem-class}. Experimental details are provided in Appendix \ref{fullexperiment1}.

\begin{figure*}[t]
    \centering
    \setlength{\subfigtopskip}{0pt}
    \setlength{\subfigcapskip}{-3pt}
    \renewcommand{\subcapsize}{\fontsize{8}{9}\selectfont}
    \setlength{\subfigbottomskip}{0pt}
    \subfigure[Tikhonov, $\beta = 2$ (ridge)]{%
        \includegraphics[height=0.18644\linewidth,trim={0 5.134bp 0 5.923bp},clip]{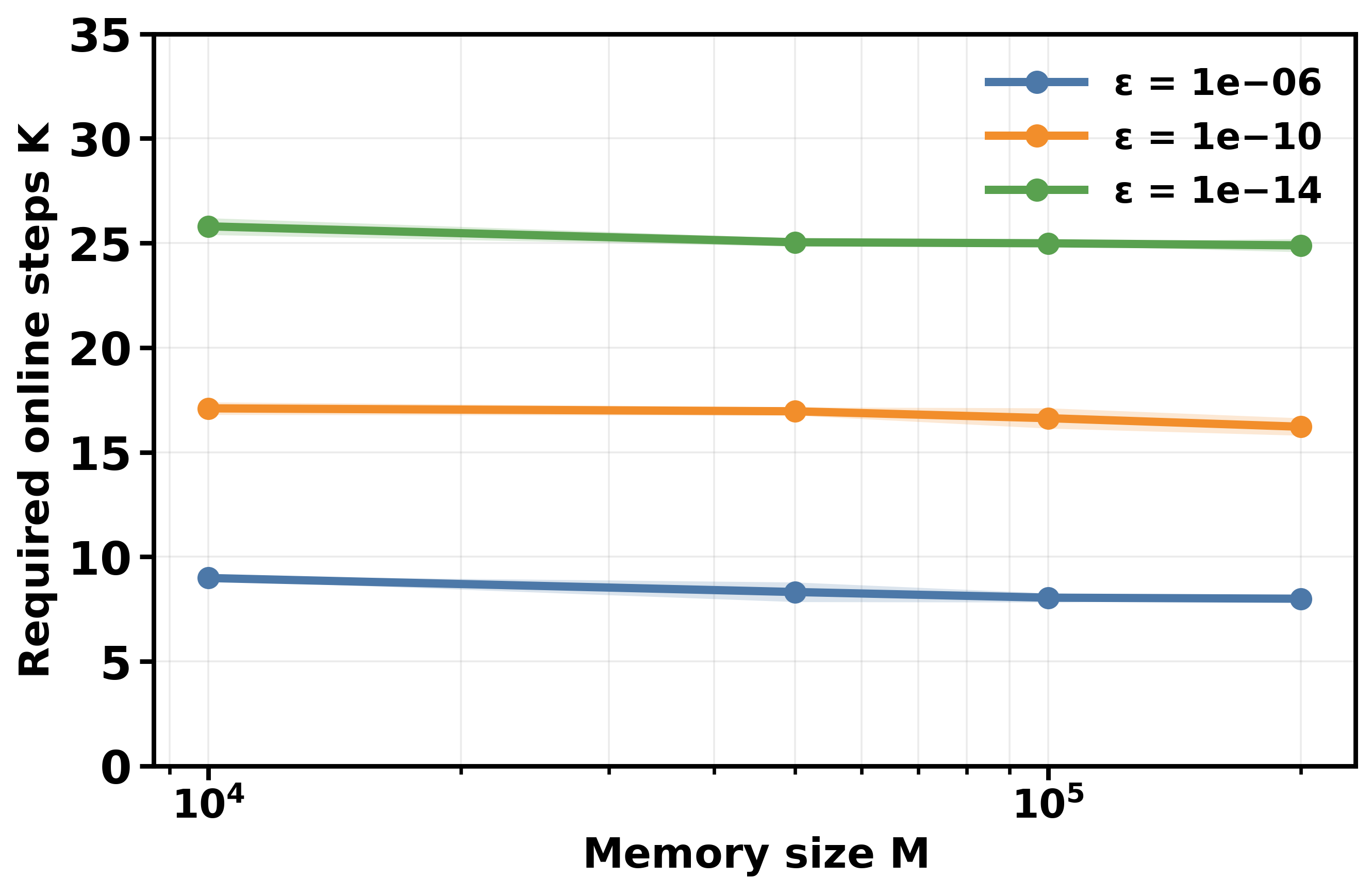}%
        \label{fig:tik_b2}}%
    \hspace{0.003\linewidth}%
    \subfigure[Tikhonov, $\beta = 4$]{%
        \includegraphics[height=0.18644\linewidth,trim={0 3.948bp 0 -1.918bp},clip]{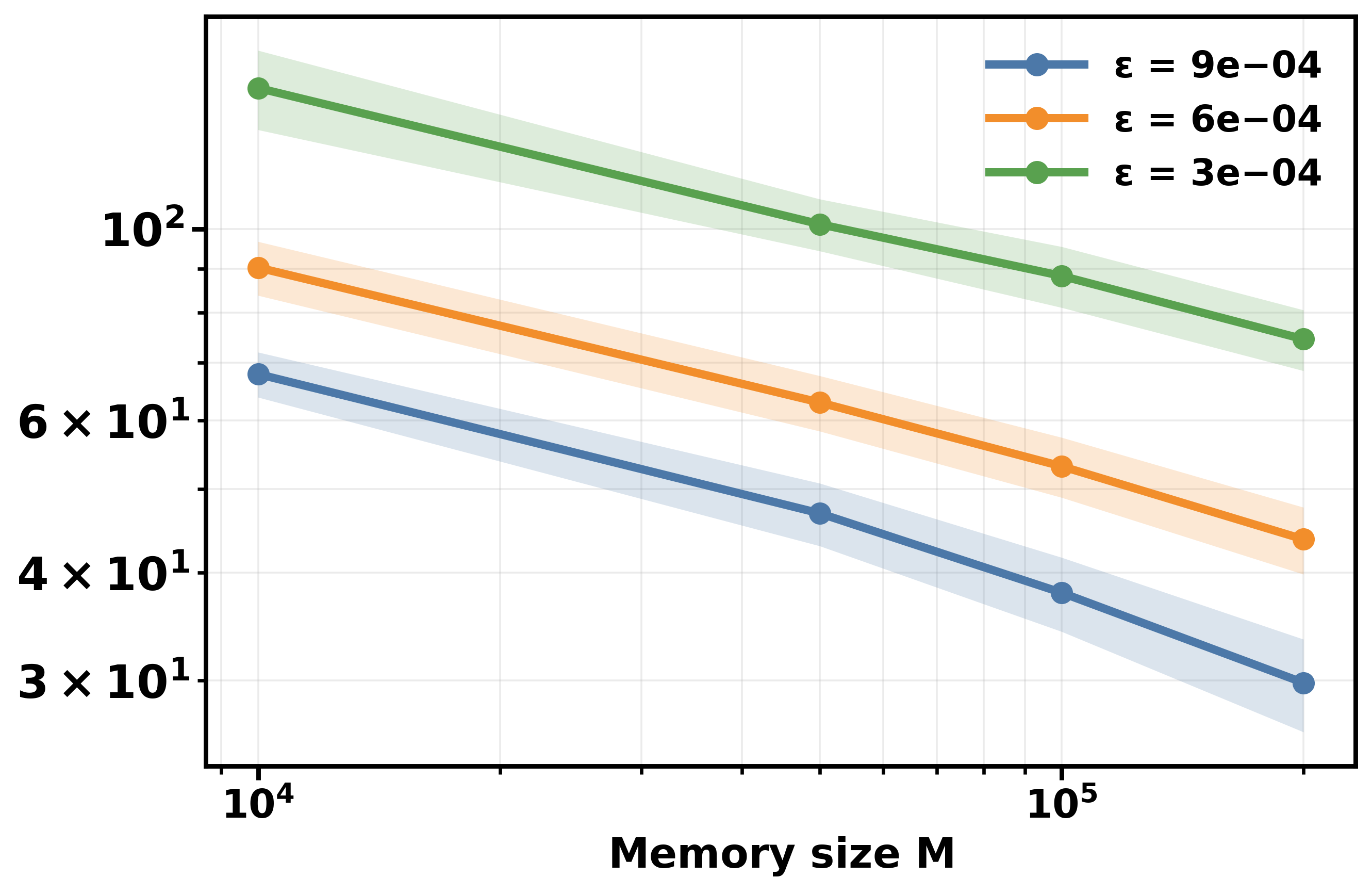}%
        \label{fig:tik_b4}}%
    \hspace{0.003\linewidth}%
    \subfigure[Tikhonov, $\beta = 6$]{%
        \includegraphics[height=0.18644\linewidth,trim={0 3.948bp 0 -1.918bp},clip]{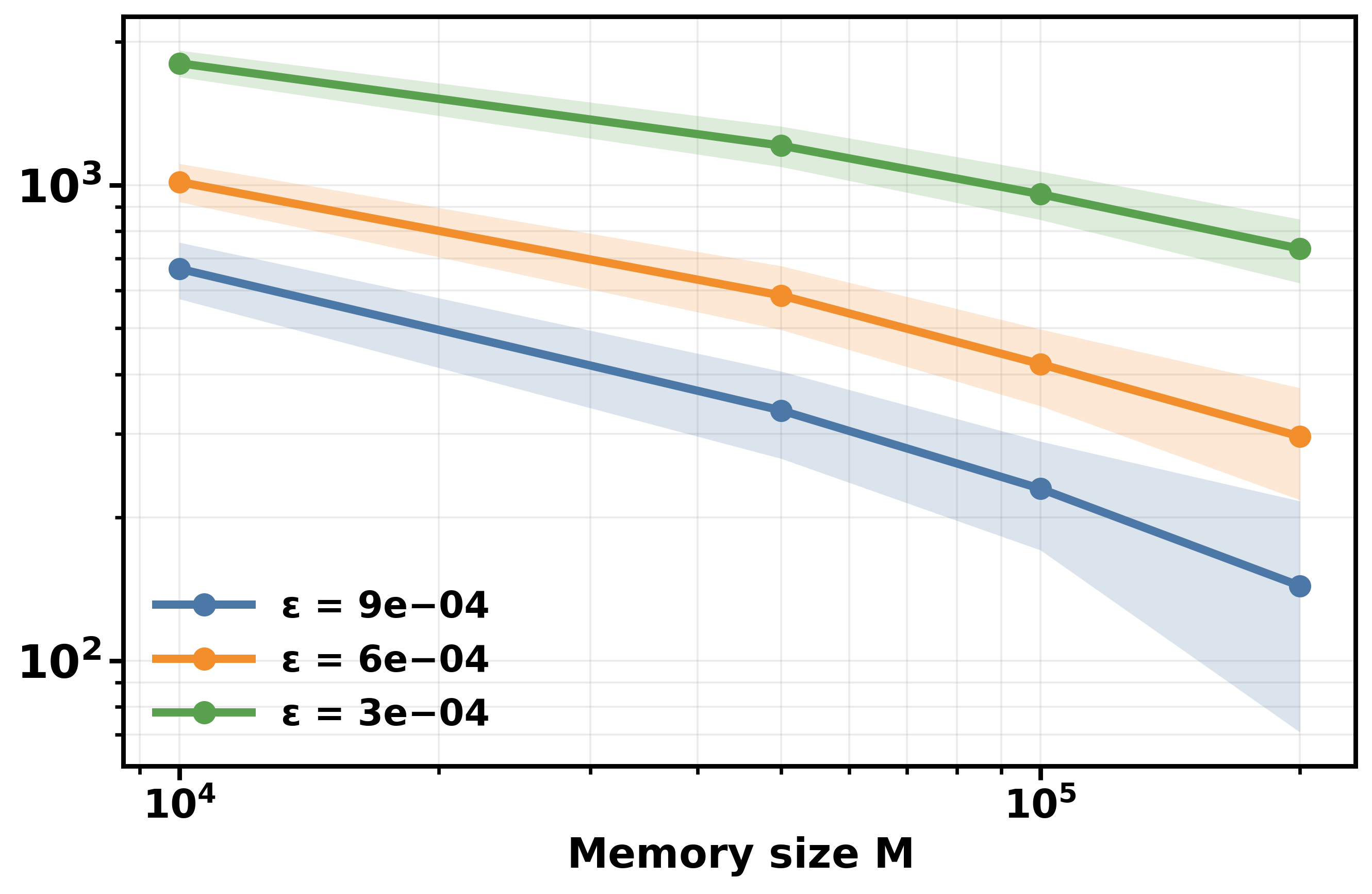}%
        \label{fig:tik_b6}}%
    \par
    \caption{Worst-case $K$ to reach accuracy $\varepsilon$ as a function of memory size $M$ on the Tikhonov family \eqref{Tihaov}. For each setting, we use 100 seeds, with an independently sampled memory set and 163916 test parameters. We report the mean worst-case $K$ across seeds, with shaded bands showing $\pm$ one sample standard deviation.}
    \label{fig:tikhonov_experiment}
\end{figure*}

Figure~\ref{fig:tikhonov_experiment} confirms the predicted tradeoff. In the ridge case (a), the required $K$ depends only weakly on the memory size $M$: PGD's linear convergence at rate $\rho = \left(1 - L_{f,2}^{-1}\mu\right)^2 \approx 0.59$ already drives the error down geometrically, leaving little room for amortization. This is the qualitative signature of Theorem~\ref{thm1}'s exponential memory cost --- a meaningful reduction in $K$ would require memory growing exponentially in $K$, far beyond the range tested here. The $\beta > 2$ panels (b, c) tell a markedly different story: increasing $M$ substantially reduces the required $K$, and this gain strengthens as $\beta$ grows, consistent with the polynomial scaling of Theorem~\ref{thm2}. Together, the three panels instantiate the substitution principle of Section~\ref{accel}: when the online optimizer is already fast (ridge), additional memory provides only marginal benefit; when it is slow (high $\beta$), memory becomes a much cheaper substitute for online iterations.

Moreover, full-range and tail-fit exponents broadly match Theorem~\ref{thm2} for \hlem{Tikhonov regression} with $\beta=4,6$ and Theorem~\ref{thm1} for its Appendix~\ref{appendix1} lower-bound construction with $\beta=2$, all with $d_\Theta=6$ (Table~\ref{tab:empirical-slopes}).
{\color{black}{We fit $\log M=a\log(1/\varepsilon)+b$ separately for each $K\in\{0,20,40,60\}$, where $\varepsilon$ is the worst-case error at the corresponding pair $(M,K)$. We report the mean slope across the four $K$ values. ``All'' uses all eight memory sizes; ``Tail'' uses the four largest. The predicted exponent is $d_\Theta$ for $\beta=2$ and $d_\Theta/\beta$ from the lower bound for $\beta>2$.}}
\hlem{For $\beta>2$, the theoretical exponent $d_\Theta/\beta$ describes the small-error scaling at fixed $K$. At nonzero $K$, the additive computation term in the bound can affect the slope over a finite fitting range, contributing to the observed differences.}
\begin{table}[htbp]
    \centering
    \caption{Dimension scaling with $d_\Theta=6$.}
    \label{tab:empirical-slopes}
    \begin{tabular}{lccc}
        \hline
        Setting & All & Tail & Predicted \\
        \hline
        $\beta=2$ & 6.78 & 5.37 & 6.00 \\
        $\beta=4$ & 1.64 & 1.57 & 1.50 \\
        $\beta=6$ & 1.26 & 1.30 & 1.00 \\
        \hline
    \end{tabular}
\end{table}
\begin{figure}[t]
    \centering
    \setlength{\subfigtopskip}{0pt}
    \setlength{\subfigcapskip}{-3pt}
    \renewcommand{\subcapsize}{\fontsize{8}{9}\selectfont}
    \setlength{\subfigbottomskip}{0pt}
    \subfigure[Pendulum-v1]{%
        \makebox[0.44\linewidth][c]{%
            \includegraphics[height=0.28435\linewidth,trim={2bp 11.717bp 2bp 5.168bp},clip]{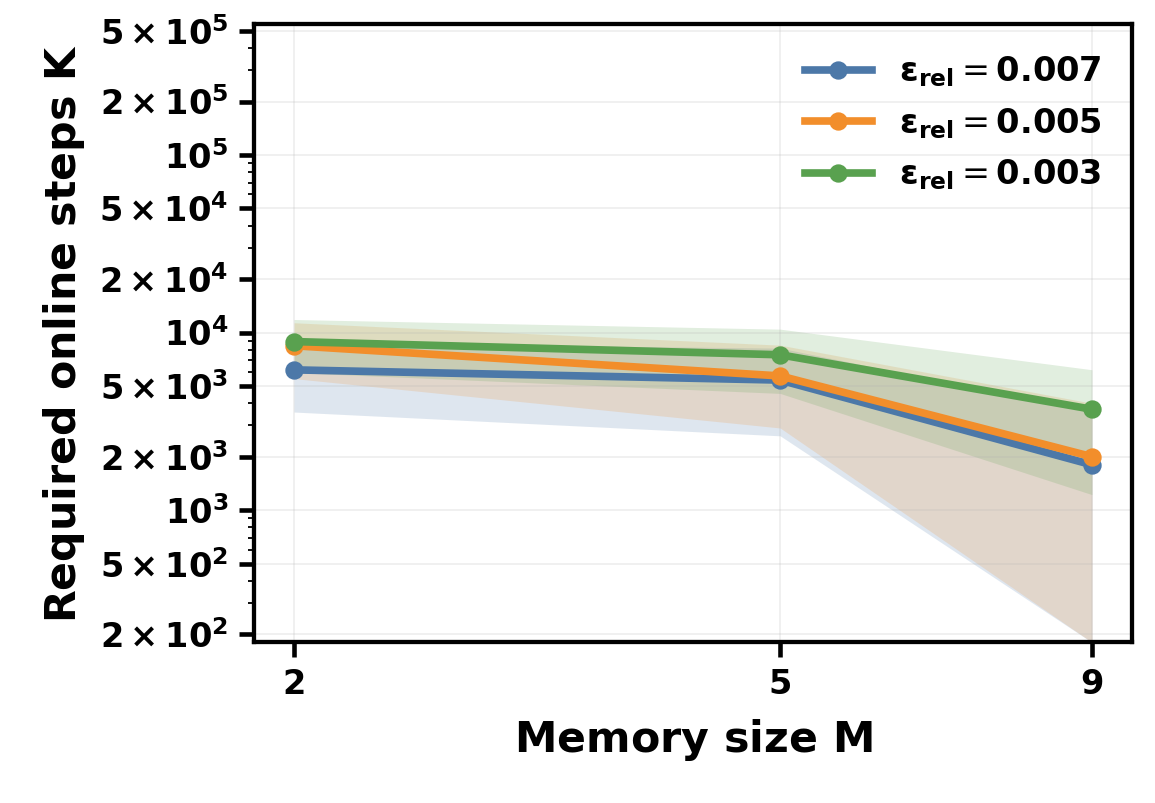}}%
        \label{fig:pendulum-memory-computation}}%
    \hspace{0.004\linewidth}%
    \subfigure[HalfCheetah-v5]{%
        \makebox[0.44\linewidth][c]{%
            \includegraphics[height=0.28435\linewidth,trim={17bp 11.717bp 2bp 5.168bp},clip]{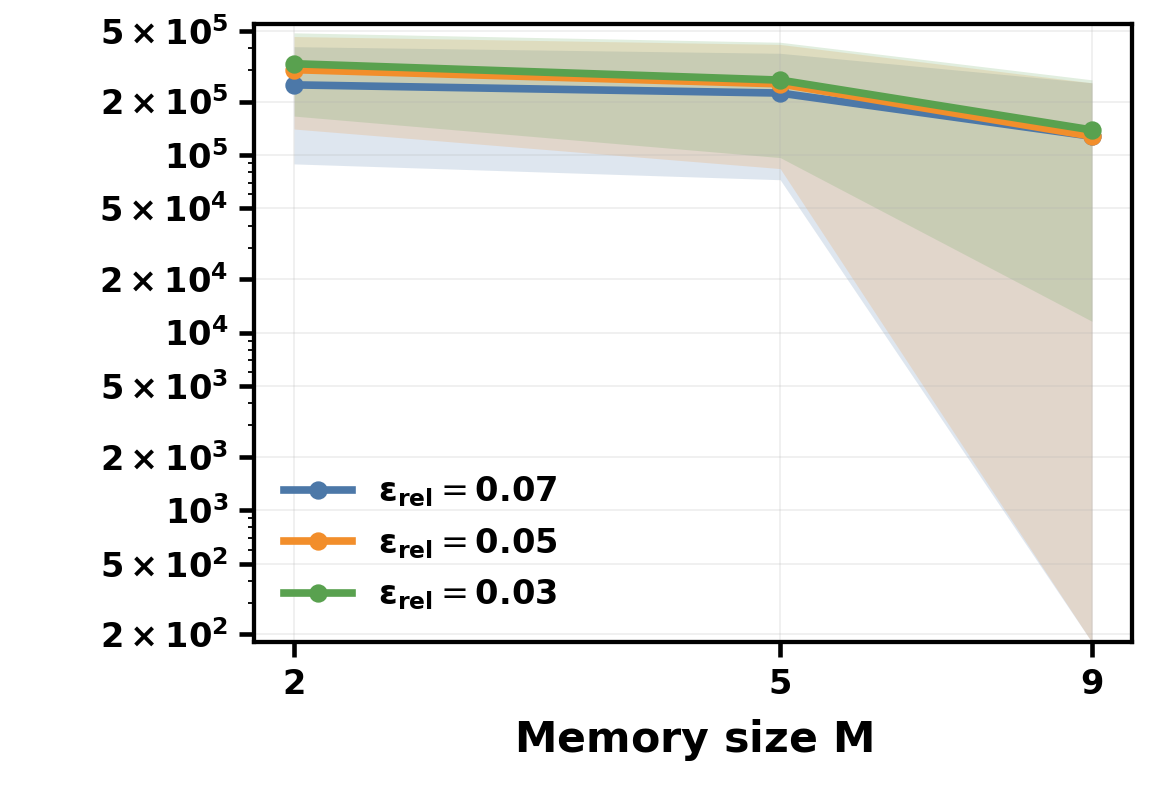}}%
        \label{fig:halfcheetah-memory-computation}}%
    \par\vspace{2pt}
    \subfigure[IMDB age prediction]{%
        \makebox[0.44\linewidth][c]{%
            \includegraphics[height=0.28435\linewidth,trim={2bp -0.180bp 2bp 5.001bp},clip]{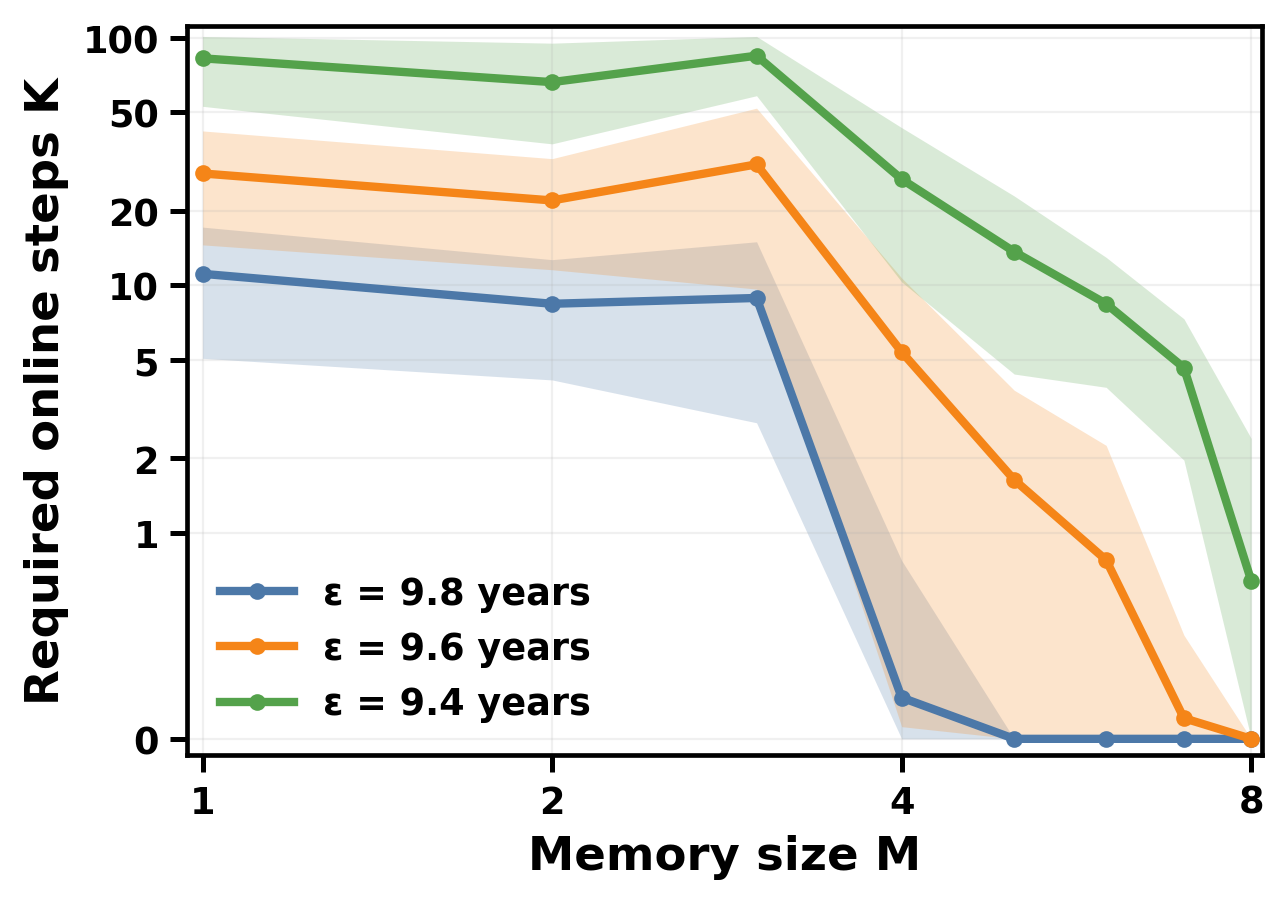}}%
        \label{fig:imdb-memory-computation}}%
    \hspace{0.004\linewidth}%
    \subfigure[\hlem{Wildfire spread}]{%
        \makebox[0.44\linewidth][c]{%
            \includegraphics[height=0.28435\linewidth,trim={2bp 4.920bp 2bp 7.716bp},clip]{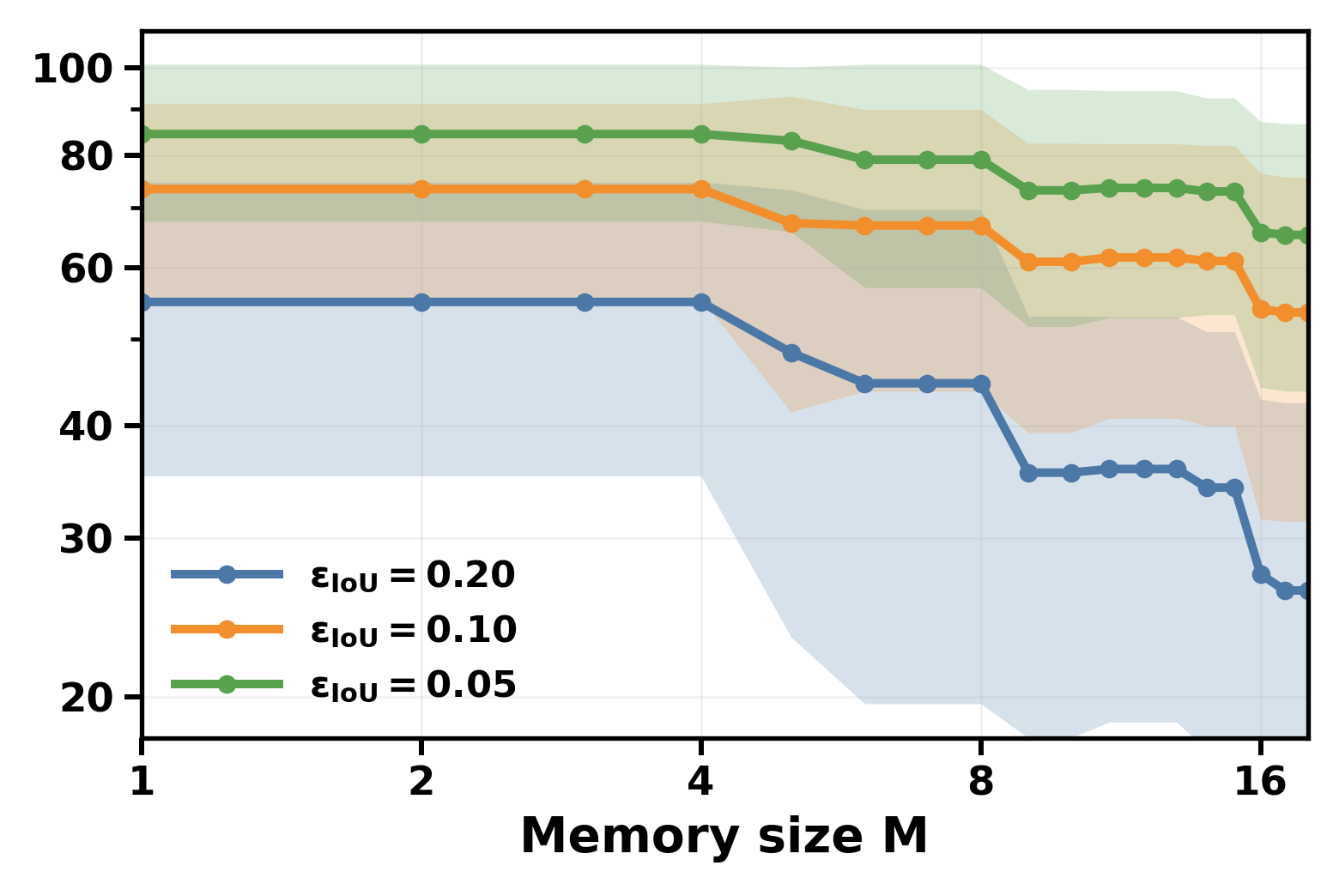}}%
        \label{fig:fire-memory-computation}}%
    \par
    \caption{Required online steps $K$ versus memory size $M$ for \texttt{Pendulum-v1} and \texttt{HalfCheetah-v5} at fixed relative-return errors (a,b; 5 tests \& 3 seeds, mean $\pm$ SE), IMDB age prediction at fixed test MAE (c; 12 test tasks and 30 seeds), and wildfire spread prediction at fixed test relative-IoU tolerances (d; 3 tests \& 30 seeds, mean $\pm$ SD).}
    \label{fig:memory-computation}
\end{figure}

\myparagraph{\hlem{Deep reinforcement learning.}} We evaluate \hlem{the} SAC algorithm on \texttt{Pendulum-v1} (Figure~\ref{fig:memory-computation}(a)) and \texttt{HalfCheetah-v5} (Figure~\ref{fig:memory-computation}(b)), with $\theta\in[0.8,1.2]$ \hlem{scaling the mass}. \hlem{This variation in mass} models robots distributing supplies in their surroundings, such as quadruped robots dispensing agricultural chemicals in fields, whose mass decreases as their payload is depleted. For each held-out task, we retrieve the nearest task-specific checkpoint and continue online optimization. Increasing memory size reduces the mean number of steps required at the strictest tested tolerances by approximately $58\%$ in both environments, illustrating the memory--computation tradeoff.

\myparagraph{IMDB age prediction.} 
We predict ages from photographs taken between 1940 and 2015, with photograph year defining the task parameter to capture variation due to changes in photographic technology. We store year-indexed checkpoints and adapt to a new task year through a few online updates from the nearest-year checkpoint. Our processed dataset contains 38,554 images. Given its modest size, we first train all parameters of ResNet-50 on training images from all non-held-out years, then fine-tune only the final residual blocks and the linear layer for each memory year and the new task year.

Figure~\ref{fig:memory-computation}(c) shows that larger memory reduces the number of online updates needed to meet fixed test MAE thresholds.
\hlem{The results suggest a possible phase transition in memory size $M$: at larger tested memory sizes and a relaxed error tolerance, no online refinement is needed ($K=0$).} \hlem{These results illustrate the memory--computation tradeoff in vision, using IMDB age prediction as a testbed for adaptation across related tasks.} Details are provided in Appendix~\ref{appIMDB}.

\paragraph{\hlem{Wildfire spread prediction.}}
Wildfire spread prediction supports real-time resource allocation. Limited online data and time-critical decisions motivate semi-amortized optimization. Our dataset consists of wildfire spread transitions on $20\times20$ grids under varying weather and landscape conditions. We characterize tasks by three dimensions: $x$- and $y$-direction spread velocities and the number of newly burning cells. \hlem{We divide each dimension into five intervals, obtaining 35 valid task bins.} We also construct nested checkpoint banks, but train all parameters of Firefighter-DResNet independently for each memory task. For each test task, we use the NN retriever to select a checkpoint and perform $K$ online fine-tuning steps.
Figure~\ref{fig:memory-computation}(d) shows that larger memory banks reduce the online updates required to reach test relative IoU tolerances in wildfire spread prediction. Details are provided in Appendix~\ref{appfire}.
\begin{rem}
In IMDB age prediction, the performance drop from $M=2$ to $M=3$ suggests that photograph year may not fully capture task similarity, leading to suboptimal checkpoint retrieval. Learning the best image-based task embedding is beyond our scope.
\end{rem}

\section{Conclusion}\label{conclusions}
We characterize memory--computation tradeoffs in semi-amortized parametric optimization under strong convexity and $\beta$-growth. The bounds link convergence rates and parametric sensitivity to acceleration's memory cost. Future work includes non-convexity, approximate offline oracles, and varying feasible sets.

\section*{AI Use Statement}
We used generative AI tools to assist with language editing, review mathematical arguments and proofs, and provide feedback on experimental methodology and result interpretation. The authors independently verified the mathematical arguments and experimental claims, reviewed all AI-assisted text, and take full responsibility for the final content of this paper. We also used generative AI tools to assist with code development; all AI-assisted code was reviewed and tested by the authors.

\bibliography{references}
\bibliographystyle{plain}

\clearpage
\appendix
\onecolumn
\setlength{\footskip}{18pt}
\section*{Appendix Contents}
\begingroup
\small
\newcommand{\appendixentry}[2]{\noindent\hyperref[#1]{\ref*{#1}\quad #2}\dotfill\pageref*{#1}\par}
\appendixentry{appendixA}{Uniform random sampling under positive reach}
\appendixentry{appendix0}{Proof of Lemma \ref{lem3}: optimality gap bound for NN initialization}
\appendixentry{appendix1}{Proof of Theorem~\ref*{thm1}}
\appendixentry{appendix2}{Results of general convex case}
\appendixentry{pfthm2}{Proof of Theorem~\ref*{thm2}}
\appendixentry{pfprop1}{Limit behavior as $\beta\to 2^+$}
\appendixentry{pfcoro1}{Proof of Corollary~\ref*{coro1}}
\appendixentry{pfcoro3}{Proof of Corollary~\ref*{coro3}}
\appendixentry{beta-growth-convergence}{Deriving the $\beta$-growth convergence guarantee}
\appendixentry{fullexperiment1}{Tikhonov regression}
\appendixentry{appIMDB}{IMDB age prediction}
\appendixentry{appfire}{Wildfire spreading experiment}
\endgroup
\bigskip
\section{Uniform random sampling under positive reach}
\label{appendixA}
Algorithm~\ref{alg:data_collector2} replaces the grid in Algorithm~\ref{alg:data_collector} with i.i.d.\ uniform samples from $\Theta$; it requires a sampling oracle but no explicit grid construction. Algorithm~\ref{alg:data_collector2} is used for sampling $\theta$ in the Tikhonov regression experiment (see Appendix \ref{fullexperiment1}).
\begin{algorithm}[H]
\caption{Offline $\Theta$-uniform random sampler}
\label{alg:data_collector2}
\begin{tcolorbox}[left=0mm,right=0mm,top=0mm,bottom=0mm]
\begin{algorithmic}
\REQUIRE Sampling budget $M_{\mathrm{STOC}}$.
\STATE \textbf{Initialize:} $\mathcal{D}=\emptyset$.
\FOR{$m=1,\ldots,M_{\mathrm{STOC}}$}
    \STATE Sample $\theta_m \sim \mathrm{Uniform}(\Theta)$.
    \STATE Solve $\bx_m^\star\in\arg\min_{\bx\in\mathcal{X}}f(\bx;\theta_m)$.
    \STATE Add the data tuple $(\theta_m,\bx_m^\star)$ to the dataset $\mathcal{D}$.
\ENDFOR
\STATE \textbf{Output:} A predictor $\mathcal{G}_{\mathcal D}:\Theta\to\mathcal X$ constructed from $\mathcal D$.
\end{algorithmic}
\end{tcolorbox}
\end{algorithm}
The covering guarantee uses the positive-reach condition in Condition~\ref{pc:geometry}. We recall the definition from \cite{federer1959curvature}.
\begin{dfn}[Reach]\label{def:reach}
For a nonempty closed set $S\subset\mathbb R^n$,
\[
\operatorname{reach}(S)
=\sup\left\{r\geq0:
\left|\arg\min_{\by\in S}\|\bx-\by\|_2\right|=1
\text{ whenever }\operatorname{dist}_2(\bx,S)<r\right\}.
\]
\end{dfn}
Condition~\ref{pc:geometry} gives $\Theta=\overline{\Theta^\circ}$ and $\operatorname{reach}((\Theta^\circ)^c)>0$. For sufficiently small $r>0$ and $\delta\in(0,1)$,
\begin{align*}
\Pr\!\left(\Theta\subseteq\bigcup_{m=1}^{M_{\mathrm{STOC}}}
\overline{\mathbb B}_2(\theta_m,r)\right)
&\overset{(i)}{\geq}1-C_\Theta r^{-d_\Theta}
\exp\!\left(-c_\Theta M_{\mathrm{STOC}}r^{d_\Theta}\right)
\overset{(ii)}{\geq}1-\delta,\\
M_{\mathrm{STOC}}
&\geq\frac1{c_\Theta r^{d_\Theta}}
\log\frac{C_\Theta r^{-d_\Theta}}{\delta}
=\mathcal O\!\left(r^{-d_\Theta}
\left(\log\frac1r+\log\frac1\delta\right)\right).
\end{align*}
Here, $(i)$ follows from Theorem~3.7 of \cite{alvarado2021geometry}, and $(ii)$ uses the sampling budget. The constants $C_\Theta,c_\Theta>0$ depend on the domain and its reach; norm equivalence changes only these constants.
\section{Proof of Lemma \ref{lem3}: optimality gap bound for NN initialization}
\label{appendix0}
Let $\pi_\mathcal{D}:\Theta\to\Theta$ denote the NN retriever in the parameter space. The initial optimality gap of the NN warm-up predictor satisfies the following bound.
\begin{lem}[Optimality gap bound for NN initialization]\label{lem3}
Under Conditions~\ref{pc:convexity}--\ref{pc:fixed-feasible-set},
\[|f(\bx^\star(\pi_\mathcal{D}(\theta));\theta)-f^{\star}(\theta)|
\;\le\; 2L_\Theta\Vert\pi_\mathcal{D}(\theta)-\theta\Vert,\,\theta\in\Theta.\]
\end{lem} 
\begin{proof}
First, we establish the Lipschitz continuity of $f^\star(\theta)$ as follows.
\begin{lem}[Lipschitz continuity of $f^\star(\cdot)$]\label{lem4}
Under Conditions~\ref{pc:convexity}--\ref{pc:fixed-feasible-set}, $f^\star(\theta)$ is Lipschitz continuous with constant $L_\Theta$; that is,
\[|f^\star(\theta_1)-f^{\star}(\theta_2)|
\;\le\; L_\Theta\Vert\theta_1-\theta_2\Vert,\,\theta_1,\,\theta_2\in\Theta.\]
\end{lem}
\begin{proof}
From \eqref{cpp}, we have
\begin{align*}
|f^\star(\theta_1)-f^\star(\theta_2)|
&=\left|\min_{\bx\in\mathcal X}f(\bx;\theta_1)-\min_{\bx\in\mathcal X}f(\bx;\theta_2)\right|\\
&\overset{(i)}{\leq}\max_{\bx\in\mathcal X}|f(\bx;\theta_1)-f(\bx;\theta_2)|\\
&\overset{(ii)}{\leq}L_\Theta\|\theta_1-\theta_2\|.
\end{align*}
Here, $(i)$ compares the two minima, and $(ii)$ uses Condition~\ref{pc:regularity}.
\end{proof}
Next, to prove Lemma~\ref{lem3},
\begin{align*}
f(\bx^\star(\pi_{\mathcal D}(\theta));\theta)-f^\star(\theta)
&=f(\bx^\star(\pi_{\mathcal D}(\theta));\theta)
-f(\bx^\star(\pi_{\mathcal D}(\theta));\pi_{\mathcal D}(\theta))
+f^\star(\pi_{\mathcal D}(\theta))-f^\star(\theta)\\
&\overset{(i)}{\leq}L_\Theta\|\pi_{\mathcal D}(\theta)-\theta\|
+|f^\star(\pi_{\mathcal D}(\theta))-f^\star(\theta)|\\
&\overset{(ii)}{\leq}2L_\Theta\|\pi_{\mathcal D}(\theta)-\theta\|.
\end{align*}
Here, $(i)$ uses Condition~\ref{pc:regularity}, and $(ii)$ uses Lemma~\ref{lem4}. This completes the proof.
\end{proof}
\section{Proof of Theorem \ref{thm1}}
\label{appendix1}
\myparagraph{Complexity upper bound.}
This part of the proof is based on the NN warm-start predictor. Let $\bx_0(\theta)=\bx^\star(\pi_{\mathcal D}(\theta))$. We write $\bx_k$ for $\bx_k(\theta)$ throughout the proofs. Then,
\begin{align*}
\min_{k\in[K]\cup\{0\}}f(\bx_k;\theta)-f^\star(\theta)
&\overset{(i)}{\leq}\rho^K\bigl(f(\bx_0;\theta)-f^\star(\theta)\bigr)\\
&\overset{(ii)}{\leq}2\rho^KL_\Theta\|\pi_{\mathcal D}(\theta)-\theta\|\\
&\overset{(iii)}{\lesssim}2\rho^KL_\Theta R_\Theta M^{-1/d_\Theta}\leq\varepsilon,
\end{align*}
Here, $(i)$ follows from Theorem~2.1 of \cite{taylor2018exact}, $(ii)$ uses Lemma~\ref{lem3}, and $(iii)$ uses the uniform grid in Algorithm~\ref{alg:data_collector}. Consequently, it suffices to choose the memory size $M$ such that
\[M\gtrsim\left(\frac{2R_\Theta L_\Theta\rho^K}{\varepsilon}\right)^{d_\Theta}.\]
The memory complexity of the strongly convex case is therefore bounded above by
\[M_\mathcal{F_\mu}(K,\varepsilon)\leq\mathcal O\!\left(\left(\frac{R_\Theta L_\Theta\rho^K}{\varepsilon}\right)^{d_\Theta}\right).\]
\myparagraph{Complexity lower bound.}
Fix $\Theta_M=\{\theta_m\}_{m=1}^M$ and a predictor $\mathcal G_{\mathcal D}$ before choosing the objective, as in Definition~\ref{def:memory}. Take
\[
\mathcal X=\mathbb B_2(0,R_{\mathcal X}),\qquad
\Theta=\mathbb B_2(0,R_\Theta),\qquad
d_{\mathcal X}\ge d_\Theta,\quad
0<\mu<L_{f,2},\quad L_{f,1}>\mu R_{\mathcal X}.
\]
Denote the auxiliary parameters as
\[
a=\sqrt{\frac{L_\Theta}
{c_q\bigl((L_{f,2}-\mu)^{-1}+\mu^{-1}\bigr)\sqrt{d_\Theta}}},
\qquad b=\frac{a}{L_{f,2}-\mu},\qquad U=b+\frac a\mu.
\]
For $r>0$ and a cube center $\theta'$ chosen below, we consider a quadratic function with a small cube bump function.
\begin{equation}\label{strong-lb-construction}
\begin{aligned}
\underline f_\pm(\bx;\theta)
&=\frac{\mu}{2}\|\bx\|_2^2
+ra\,h_b\!\left(\frac{x_1}{\sqrt r}\pm Uq\!\left(\frac{\theta}{r}\right)\right),\\
h_b(t)&=
\begin{cases}
t^2/(2b),&|t|\le b,\\
|t|-b/2,&|t|>b,
\end{cases}
\qquad q(s)=\prod_{j=1}^{d_\Theta}\phi_j(s_j),\\
\phi_j(s)&=1\quad\text{if }|s-\theta'_j/r|\le\tfrac12,\qquad
\phi_j(s)=0\quad\text{if }|s-\theta'_j/r|\ge1,\\
0&\le\phi_j\le1,\qquad |\phi_j'|\le c_q.
\end{aligned}
\end{equation}
$x_1$ denotes the first component of the high-dimensional vector variable $\bx$. The bump function ensures that the two objectives coincide outside a small cube of $\Theta$. If the memory size $M$ is insufficient, this region can contain no sampled parameters, yielding identical warm-start predictions at $\theta'$ for the two objectives $f_\pm$. Next, we verify that the constructed objectives $f_\pm$ satisfy the conditions in Definition~\ref{def:problem-class} and Assumption~\ref{a6}. For $r$ sufficiently small that $a\sqrt r\leq L_{f,1}-\mu R_{\mathcal X}$,
\begin{align*}
\mu I_{d_{\mathcal X}}
&\preceq\nabla_\bx^2\underline f_\pm(\bx;\theta)
\overset{(iv)}{\preceq}\left(\mu+\frac ab\right)I_{d_{\mathcal X}}
=L_{f,2}I_{d_{\mathcal X}},\\
\|\nabla_\theta\underline f_\pm(\bx;\theta)\|_2
&\overset{(v)}{\leq}ac_qU\sqrt{d_\Theta}=L_\Theta,\\
\|\nabla_\bx\underline f_\pm(\bx;\theta)\|_2
&\overset{(vi)}{\leq}\mu R_{\mathcal X}+a\sqrt r\le L_{f,1}.
\end{align*}
Here, $(iv)$ uses $0\leq h_b''\leq1/b$ a.e., $(v)$ uses $|h_b'|\leq1$ and $|\partial_jq|\leq c_q$, and $(vi)$ is the triangle inequality.

If $r$ is sufficiently small that $2r\sqrt{d_\Theta}\le R_\Theta$ and
$M<(R_\Theta/(2r\sqrt{d_\Theta}))^{d_\Theta}$, cube packing gives a center $\theta'$ whose cube contains no stored parameter. Hence,
\begin{align*}
q(\theta_m/r)&=0,\quad m\in[M],\qquad q(\theta'/r)=1,\\
\bx_+^\star(\theta_m)&=\bx_-^\star(\theta_m)=\mathbf0
\quad\Longrightarrow\quad
\bx_0(\theta')=\mathcal G_{\mathcal D}(\theta').
\end{align*}
The analytical solution is given by
\[\bx_\pm^\star(\theta')=\mp\frac{a\sqrt r}{\mu}\mathbf e_1.\]
Specifically, we know $\frac{[\bx_+^\star(\theta')]_1}{\sqrt r}+U=b$ and $\frac{[\bx_-^\star(\theta')]_1}{\sqrt r}-U=-b$. Together with the chosen initialization, these identities ensure that all PGD iterates remain in the region where the Huber term is linear and the objective has curvature $\mu$. So the first component $x_{0,1}$ of the initial solution $\bx_0(\theta')$ satisfies
\[\max_\pm|x_{0,1}-[\bx_\pm^\star(\theta')]_1|{\geq}\frac12
|[\bx_+^\star(\theta')]_1-[\bx_-^\star(\theta')]_1|
=\frac{a\sqrt r}{\mu}.\]
This inequality implies that the predicted warm start must be far from at least one of the two minimizers, $[\bx_+^\star(\theta')]_1$ and $[\bx_-^\star(\theta')]_1$. Next, by $\mu$-strong convexity, we have
\begin{align}\label{1lb}\max_\pm\bigl(\underline f_\pm(\bx_0;\theta')-\underline f_\pm^\star(\theta')\bigr){\geq}\frac{\mu}{2}
\max_\pm|x_{0,1}-[\bx_\pm^\star(\theta')]_1|^2
\geq\frac{a^2r}{2\mu}.\end{align}
The optimizer satisfies
\[
\nabla_\bx\underline f_\pm\!\left(\mp\frac{a\sqrt r}{\mu}\mathbf e_1;\theta'\right)=\mathbf0,
\qquad U-\frac a\mu=b.
\]
Choose the $+$ sign for $x_{0,1}\geq0$ and the $-$ sign otherwise. Write $\underline f$ for the chosen objective. For the $+$ sign, on $x_1\geq-a\sqrt r/\mu$ and $a\sqrt r/\mu\leq\mu R_{\mathcal X}/(2L_{f,2})$, we write the projected gradient descent as the linear combination of the current solution and the corresponding optimal solution as follows:
\begin{align*}
\underline f(\bx;\theta')-\underline f^\star(\theta')
&=\frac{\mu}{2}\left(x_1+\frac{a\sqrt r}{\mu}\right)^2
+\frac{\mu}{2}\sum_{j=2}^{d_{\mathcal X}}x_j^2,\\
\left\|\bx_k-\frac1{L_{f,2}}\nabla_\bx\underline f(\bx_k;\theta')\right\|_2
&=\left\|\left(1-\frac{\mu}{L_{f,2}}\right)\bx_k
+\frac{\mu}{L_{f,2}}\bx^\star(\theta')\right\|_2\\
&\overset{(vii)}{\leq}\left(1-\frac{\mu}{L_{f,2}}\right)R_{\mathcal X}
+\frac{\mu}{L_{f,2}}\frac{a\sqrt r}{\mu}\le R_{\mathcal X},
\end{align*}
Here, $(vii)$ makes projection inactive. Then, for the update of the first component, we have
\[x_{k+1,1}+\frac{a\sqrt r}{\mu}
=\left(1-\frac{\mu}{L_{f,2}}\right)
\left(x_{k,1}+\frac{a\sqrt r}{\mu}\right)\ge0.\]
Thus, similarly to \eqref{1lb}, we obtain
\begin{align*}
\min_{k\in[K]\cup\{0\}}\bigl(\underline f(\bx_k;\theta')-\underline f^\star(\theta')\bigr)
\overset{(viii)}{=}\underline f(\bx_K;\theta')-\underline f^\star(\theta')
\geq\frac{\mu}{2}\left(x_{K,1}+\frac{a\sqrt r}{\mu}\right)^2
\overset{(ix)}{\geq}\frac{a^2\rho^K}{2\mu}r.
\end{align*}
Here, $(viii)$ uses descent, and $(ix)$ iterates the lower bound with $\rho=(1-\mu/L_{f,2})^2$ for $K$ steps. Finally, choose $r=4\mu\varepsilon/(a^2\rho^K)$. All restrictions on $r$ hold when
\[
\varepsilon\le\rho^K\min\left\{
\frac{\mu^3R_{\mathcal X}^2}{16L_{f,2}^2},
\frac{a^2R_\Theta}{8\mu\sqrt{d_\Theta}},
\frac{(L_{f,1}-\mu R_{\mathcal X})^2}{4\mu}\right\}.
\]
Then,
\[\min_{k\in[K]\cup\{0\}}\bigl(\underline f(\bx_k;\theta')-\underline f^\star(\theta')\bigr)\geq\frac{a^2\rho^K}{2\mu}\frac{4\mu\varepsilon}{a^2\rho^K}
=2\varepsilon>\varepsilon.\]
We thus obtain the following information-theoretic lower bound on the memory budget:
\begin{align*}
M_{\mathcal{F}_\mu}(K,\varepsilon)
\geq\left(\frac{R_\Theta}{2r\sqrt{d_\Theta}}\right)^{d_\Theta}
=\left(\frac{a^2R_\Theta\rho^K}{8\mu\sqrt{d_\Theta}\,\varepsilon}\right)^{d_\Theta}=\Omega\!\left(\left(\frac{R_\Theta L_\Theta\rho^K}{\varepsilon}\right)^{d_\Theta}\right).
\end{align*}
\begin{rem}[Norm change in the lower bound proof]
For a fixed finite-dimensional norm, norm equivalence changes only the geometric constants in the Euclidean packing bound \citep[Theorem~2.1]{jin2016introduction}.
\end{rem}
\section{Results of general convex case}\label{appendix2}
 The qualitative memory--computation tradeoff for the general convex smooth case is characterized in Theorem \ref{thm3}.
\begin{thm}\label{thm3}
Under Conditions~\ref{pc:convexity}--\ref{pc:fixed-feasible-set}, the memory
complexity sufficient to guarantee error tolerance $\varepsilon$ under a fixed online budget $K$ satisfies the following upper and lower bounds. For the upper bound, we use the NN warm-start predictor.
\[
M_\mathcal{F}(K,\varepsilon)
\le
\mathcal O\!\left(
\left(
\frac{R_\Theta L_\Theta}{K\varepsilon^2}
\right)^{d_\Theta}
\right).
\]
Moreover, fix $\beta>2$ and $0<\Phi(\beta)\leq\bar{\Phi}(\beta)$,
with $\bar{\Phi}(\beta):=\min\left\{\frac{L_{f,2}}{2\beta(\beta-1)(R_\mathcal{X}+R_\Theta)^{\beta-2}},\frac{L_{f,1}}{\beta (R_\mathcal{X}+R_\Theta)^{\beta-1}}\right\}.$ The general convex class contains a
hard $\beta$-growth subclass and satisfies, for each fixed $\beta>2$,
\begin{equation}\label{lbthm3}
M_\mathcal{F}(K,\varepsilon)
\ge M_{\mathcal{F}_\beta}(K,\varepsilon)\ge 
\Omega\!\left(
(L_\Theta R_\Theta)^{d_\Theta}\left[
\varepsilon^{-\frac{\beta-2}{\beta}}
-C_{\mathrm{lb}}(\beta)K
\right]_+^{\frac{d_\Theta}{\beta-2}}\right).
\end{equation}
\end{thm}
\noindent
Here
$C_{\mathrm{lb}}(\beta)
=4\beta(\beta-2)\Phi(\beta)^{2/\beta}/L_{f,2}$. The lower bound holds for all measurable predictors.
\begin{proof}
\myparagraph{Complexity upper bound.}
Let $\bx^\star=\bx^\star(\theta)$ and
$k^\star\in\arg\min_{k\in[K]}\|\bx_k-\bx_{k-1}\|_2$. $\bx_0=\bx^\star(\pi_\mathcal{D}(\theta))$ is generated by the NN predictor. The descent lemma of PGD \citep[Lemma~2.6]{beck2010gradient} gives
\begin{align}
\frac{L_{f,2}}2\sum_{k=1}^K\|\bx_k-\bx_{k-1}\|_2^2
&\leq f(\bx_0;\theta)-f(\bx_K;\theta)
\leq f(\bx_0;\theta)-f^\star(\theta),\nonumber\\
\|\bx_{k^\star}-\bx_{k^\star-1}\|_2
&\leq\sqrt{\frac{2(f(\bx_0;\theta)-f^\star(\theta))}{L_{f,2}K}}.\label{gua1}
\end{align}
By convexity and smoothness, we have
\begin{align}
f(\bx_{k-1};\theta)-f^\star(\theta)
&\leq\langle\nabla_\bx f(\bx_{k-1};\theta),\bx_{k-1}-\bx^\star\rangle,\label{convex}\\
f(\bx_k;\theta)-f(\bx_{k-1};\theta)
&\leq\langle\nabla_\bx f(\bx_{k-1};\theta),\bx_k-\bx_{k-1}\rangle
+\frac{L_{f,2}}2\|\bx_k-\bx_{k-1}\|_2^2,\label{smooth}
\end{align}
and by the PGD projection condition,
\begin{align}
\bx_{k-1}-L_{f,2}^{-1}\nabla_\bx f(\bx_{k-1};\theta)-\bx_k
&\in\mathcal N_{\mathcal X}(\bx_k),\nonumber\\
\langle\nabla_\bx f(\bx_{k-1};\theta),\bx_k-\bx^\star\rangle
&\leq L_{f,2}\langle\bx_{k-1}-\bx_k,\bx_k-\bx^\star\rangle,\nonumber
\end{align}
where $\mathcal N_{\mathcal X}(\bx_k)$ denotes the normal cone of $\mathcal{X}$ at $\bx\in\mathcal{X}$. Thus,
\begin{align}
\min_{k\in[K]\cup\{0\}}f(\bx_k;\theta)-f^\star(\theta)
&\leq f(\bx_{k^\star};\theta)-f^\star(\theta)\nonumber\\
&\leq\frac{L_{f,2}}2\|\bx_{k^\star}-\bx_{k^\star-1}\|_2^2
+L_{f,2}\|\bx_{k^\star}-\bx_{k^\star-1}\|_2\|\bx_{k^\star}-\bx^\star\|_2\nonumber\\
&\overset{(i)}{\leq}\frac{f(\bx_0;\theta)-f^\star(\theta)}K
+\sqrt{\frac{2L_{f,2}(f(\bx_0;\theta)-f^\star(\theta))}K}
\|\bx_{k^\star}-\bx^\star\|_2\nonumber\\
&\overset{(ii)}{\leq}\frac{f(\bx_0;\theta)-f^\star(\theta)}K
+2\nu_{\mathcal X}R_{\mathcal X}
\sqrt{\frac{2L_{f,2}(f(\bx_0;\theta)-f^\star(\theta))}K}.\label{stage1result}
\end{align}
Here, $(i)$ uses \eqref{gua1}, and $(ii)$ uses the compactness of $\mathcal{X}$ (Condition~\ref{pc:geometry}) and the norm-change inequality, i.e.,
\begin{equation}\label{norm_change}
\|\bx\|_2\leq\nu_{\mathcal X}\|\bx\|,\qquad \bx\in\mathbb R^{d_{\mathcal X}}.
\end{equation}

It is sufficient to require
\begin{align}
\frac{f(\bx_0;\theta)-f^\star(\theta)}K
+2\nu_{\mathcal X}R_{\mathcal X}
\sqrt{\frac{2L_{f,2}(f(\bx_0;\theta)-f^\star(\theta))}K}
&\leq\varepsilon,\label{sufficient_condition_convex}\\
\left(\sqrt{\frac{f(\bx_0;\theta)-f^\star(\theta)}K}
+\nu_{\mathcal X}R_{\mathcal X}\sqrt{2L_{f,2}}\right)^2
&\leq 2L_{f,2}\nu_{\mathcal X}^2R_{\mathcal X}^2+\varepsilon,\label{stage2quadratic}\\
f(\bx_0;\theta)-f^\star(\theta)
&\leq K\left(\sqrt{2L_{f,2}\nu_{\mathcal X}^2R_{\mathcal X}^2+\varepsilon}
-\nu_{\mathcal X}R_{\mathcal X}\sqrt{2L_{f,2}}\right)^2.\nonumber
\end{align}
By Lemma~\ref{lem3} and the uniform grid,
\begin{align*}
f(\bx_0;\theta)-f^\star(\theta)
&\leq2L_\Theta\|\theta-\pi_{\mathcal D}(\theta)\|
\lesssim2L_\Theta R_\Theta M^{-1/d_\Theta}\\
&\leq K\left(\sqrt{2L_{f,2}\nu_{\mathcal X}^2R_{\mathcal X}^2+\varepsilon}
-\nu_{\mathcal X}R_{\mathcal X}\sqrt{2L_{f,2}}\right)^2,
\end{align*}
so it suffices to choose
\begin{align*}
M&\gtrsim\left(\frac{2R_\Theta L_\Theta}
{K\left(\sqrt{2L_{f,2}\nu_{\mathcal X}^2R_{\mathcal X}^2+\varepsilon}
-\nu_{\mathcal X}R_{\mathcal X}\sqrt{2L_{f,2}}\right)^2}\right)^{d_\Theta}\\
&=\left(\frac{2R_\Theta L_\Theta
\left(\sqrt{2L_{f,2}\nu_{\mathcal X}^2R_{\mathcal X}^2+\varepsilon}
+\nu_{\mathcal X}R_{\mathcal X}\sqrt{2L_{f,2}}\right)^2}
{K\varepsilon^2}\right)^{d_\Theta}
\overset{(iii)}{\sim}\left(\frac{16L_{f,2}\nu_{\mathcal X}^2R_{\mathcal X}^2R_\Theta L_\Theta}
{K\varepsilon^2}\right)^{d_\Theta},
\end{align*}
Here, $(iii)$ takes $\varepsilon\downarrow0$ with the class constants fixed. The resulting upper bound on memory complexity is
\[M_\mathcal{F}(K,\varepsilon)\leq\mathcal O\!\left(\left(\frac{R_\Theta L_\Theta}{K\varepsilon^2}\right)^{d_\Theta}\right).\]

\myparagraph{Complexity lower bound.}
Fix $\beta>2$ and $0<\Phi(\beta)\le\bar{\Phi}(\beta)$ independently of $r,M,K,\varepsilon$. We use $\Phi$ for $\Phi(\beta)$ and $\bar{\Phi}$ for $\bar{\Phi}(\beta)$ to ease the burden of notation. Take
$\mathcal X=\mathbb B_2(0,R_{\mathcal X})$ and
$\Theta=\mathbb B_2(0,R_{\Theta})$, with $d_{\mathcal X}\ge d_\Theta$.
Let $q:\mathbb R^{d_\Theta}\to\mathbb R^{d_\Theta}$ be a smooth bump such that
\[
\operatorname{supp}(q)\subseteq\{s:\|s-\theta'/r\|_2\le1\},
\qquad q(\theta'/r)=\mathbf e_1,\qquad
\|q(s)\|_2\le1,\quad\left\|\frac{dq(s)}{ds}\right\|_{2}\le c_q.
\]
For a cube center $\theta'$ chosen below, writing $R:=R_\Theta+R_\mathcal{X}$ for brevity, consider
\begin{equation}\label{polynomialclass}
\underline f_\pm(\bx;\theta)
=\Phi\left\|\bx\pm\frac{U r}{R}
\begin{bmatrix}q(\theta/r)\\\mathbf0\end{bmatrix}\right\|_2^\beta,
\qquad
\bx_\pm^\star(\theta)=\mp\frac{U r}{R}
\begin{bmatrix}q(\theta/r)\\\mathbf0\end{bmatrix}.
\end{equation}
Choose the scale to satisfy
\begin{equation}\label{general-lb-scale}
0<r\le\min\left\{\frac{R_{\Theta}}{4\sqrt{d_\Theta}},
\frac{R}{U}\min\left\{{R_{\mathcal X}},R_{\Theta}\right\}\right\},\,U=\min\left\{1,\frac{L_\Theta}{\beta c_q\Phi R^{\beta-2}}\right\}.
\end{equation}
Then $\bx_\pm^\star(\theta)\in\mathcal X$ and
$\|\bx-\bx_\pm^\star(\theta)\|_2\le R_{\mathcal X}+U r/R\le R$. Hence, we validate the problem class described in Definition \ref{def:problem-class} and Assumption \ref{a7} here,
\begin{align*}
\|\nabla_\bx^2\underline f_\pm(\bx;\theta)\|_2
&\overset{(iv)}{=}\beta(\beta-1)\Phi\|\bx-\bx_\pm^\star(\theta)\|_2^{\beta-2}
\le\beta(\beta-1)\Phi R^{\beta-2}\le\frac{L_{f,2}}2,\\
\|\nabla_\bx\underline f_\pm(\bx;\theta)\|_2
&=\beta\Phi\|\bx-\bx_\pm^\star(\theta)\|_2^{\beta-1}
\le\beta\Phi R^{\beta-1}\le{L_{f,1}},\\
\|\nabla_\theta\underline f_\pm(\bx;\theta)\|_2
&\overset{(v)}{\leq}\beta\Phi\|\bx-\bx_\pm^\star(\theta)\|_2^{\beta-1}
\frac{U r}R\frac{c_q}{r}
\le\beta c_q\Phi U R^{\beta-2}\le{L_\Theta},\\
\underline f_\pm(\bx;\theta)-\underline f_\pm^\star(\theta)
&\overset{(vi)}{=}\Phi\|\bx-\bx_\pm^\star(\theta)\|_2^\beta.
\end{align*}
Here, $(iv)$ is the largest Hessian eigenvalue, $(v)$ uses the chain rule, and $(vi)$ uses $\underline f_\pm^\star=0$. Norm equivalence gives Condition~\ref{pc:regularity}; $(vi)$ gives Assumption~\ref{a7}.

Fix $\Theta_M$ before choosing the objective. If
$M\lesssim(R_{\Theta}/r)^{d_\Theta}$, ball packing gives an empty ball with center $\theta'$. Thus,
\begin{align}
q(\theta_m/r)
&=0,\quad m\in[M],\qquad
\bx_+^\star(\theta_m)=\bx_-^\star(\theta_m)=\mathbf0,
\nonumber\\
\bx_0
&=\mathcal G_{\mathcal D}(\theta'),\qquad
\bx_\pm^\star(\theta')=\mp\frac{Ur}{R}\mathbf e_1,
\nonumber\\
\max_\pm\|\bx_0-\bx_\pm^\star(\theta')\|_2
&\overset{(vii)}{\geq}
\frac12\|\bx_+^\star(\theta')-\bx_-^\star(\theta')\|_2
=\frac{Ur}{R}.
\label{general-lb-initial-distance}
\end{align}
Here, $(vii)$ is the triangle inequality.

Fix one sign ($+$ or $-$) with respect to the larger $\|\bx_0-\bx_\pm^\star(\theta')\|_2$, and write $\underline f$ and $\bx^\star(\theta')$ for its objective and the corresponding optimizer. Since $\bar{\Phi}:=\min\left\{\frac{L_{f,2}}{2\beta(\beta-1)(R_\mathcal{X}+R_\Theta)^{\beta-2}},\frac{L_{f,1}}{\beta (R_\mathcal{X}+R_\Theta)^{\beta-1}}\right\}$,
\[
0\le\frac{\beta\Phi}{L_{f,2}}\|\bx_k-\bx^\star(\theta')\|_2^{\beta-2}
\le\frac{\beta\Phi R^{\beta-2}}{L_{f,2}}
\le\frac1{2(\beta-1)}<1,
\]
the unprojected update is a convex combination of $\bx_k$ and $\bx^\star(\theta')$, so the projector in projected gradient descent becomes ineffective, thus,
\begin{align}
\bx_{k+1}
&=\left(1-\frac{\beta\Phi}{L_{f,2}}\|\bx_k-\bx^\star(\theta')\|_2^{\beta-2}\right)\bx_k
+\frac{\beta\Phi}{L_{f,2}}\|\bx_k-\bx^\star(\theta')\|_2^{\beta-2}\bx^\star(\theta')
\in\mathcal X,\nonumber\\
\|\bx_{k+1}-\bx^\star(\theta')\|_2
&=\|\bx_k-\bx^\star(\theta')\|_2
\left(1-\frac{\beta\Phi}{L_{f,2}}\|\bx_k-\bx^\star(\theta')\|_2^{\beta-2}\right).\label{general-lb-recurrence}
\end{align}
\eqref{general-lb-recurrence} shows that the gradient descent update can be written as a contraction toward the optimizer.

\myparagraph{Case $\beta\ge3$.}
By \eqref{general-lb-recurrence},
\begin{align*}
\|\bx_{k+1}-\bx^\star(\theta')\|_2^{-(\beta-2)}
-\|\bx_k-\bx^\star(\theta')\|_2^{-(\beta-2)}
&=\frac{\left(1-\frac{\beta\Phi}{L_{f,2}}\|\bx_k-\bx^\star(\theta')\|_2^{\beta-2}\right)^{-(\beta-2)}-1}
{\|\bx_k-\bx^\star(\theta')\|_2^{\beta-2}}\\
&\overset{(viii)}{\leq}
\frac{\beta(\beta-2)\Phi/L_{f,2}}
{1-\frac{\beta(\beta-2)\Phi}{L_{f,2}}\|\bx_k-\bx^\star(\theta')\|_2^{\beta-2}}
\overset{(ix)}{\leq}\frac{4\beta(\beta-2)\Phi}{L_{f,2}}.
\end{align*}
Here, $(viii)$ uses Bernoulli's inequality, and $(ix)$ uses
$\beta(\beta-2)\Phi\|\bx_k-\bx^\star(\theta')\|_2^{\beta-2}/L_{f,2}\le1/2$.

\myparagraph{Case $\beta\in(2,3)$.}
Instead,
\begin{align*}
\|\bx_{k+1}-\bx^\star(\theta')\|_2^{-(\beta-2)}
-\|\bx_k-\bx^\star(\theta')\|_2^{-(\beta-2)}
&=\frac{\beta-2}{\|\bx_k-\bx^\star(\theta')\|_2^{\beta-2}}
\int_0^{\frac{\beta\Phi}{L_{f,2}}\|\bx_k-\bx^\star(\theta')\|_2^{\beta-2}}
(1-t)^{-(\beta-1)}\,\mathrm dt\\
&\overset{(x)}{\leq}\frac{\beta(\beta-2)\Phi}{L_{f,2}}
\left(1-\frac{\beta\Phi}{L_{f,2}}\|\bx_k-\bx^\star(\theta')\|_2^{\beta-2}\right)^{-(\beta-1)}\\
&\overset{(xi)}{\leq}\frac{4\beta(\beta-2)\Phi}{L_{f,2}}.
\end{align*}
Here, $(x)$ bounds the integrand by its endpoint value, and $(xi)$ uses
$\beta\Phi\|\bx_k-\bx^\star(\theta')\|_2^{\beta-2}/L_{f,2}\le1/[2(\beta-1)]$.

For a positive bracket, the two cases give the following sufficient radius and memory bound:
\begin{align}
\|\bx_K-\bx^\star(\theta')\|_2^{-(\beta-2)}
&\overset{(xii)}{\leq}\|\bx_0-\bx^\star(\theta')\|_2^{-(\beta-2)}
+\frac{4\beta(\beta-2)\Phi}{L_{f,2}}K\nonumber\\
&\overset{(xiii)}{\leq}\left(\frac{U r}{R}\right)^{-(\beta-2)}
+\frac{4\beta(\beta-2)\Phi}{L_{f,2}}K,\nonumber
\end{align}
where $(xii)$ sums the one-step bounds in the two cases above, $(xiii)$ uses \eqref{general-lb-initial-distance}, which bounds the initial solution gap. Thus,
\begin{align}
\min_{k\in[K]\cup\{0\}}\bigl(\underline f(\bx_k;\theta')-\underline f^\star(\theta')\bigr)
&\overset{(xiv)}{=}\Phi\|\bx_K-\bx^\star(\theta')\|_2^\beta\nonumber\\
&\geq\Phi\left[
\left(\frac{U r}{R}\right)^{-(\beta-2)}
+\frac{4\beta(\beta-2)\Phi}{L_{f,2}}K
\right]^{-\frac{\beta}{\beta-2}},\label{general-lb-rate}
\end{align}
Here, $(xiv)$ is the property of projected gradient descent. Thus, to ensure $\min_{k\in[K]\cup\{0\}}\bigl(\underline f(\bx_k;\theta')-\underline f^\star(\theta')\bigr)>\varepsilon$, it suffices to require
\begin{align}
\left(\frac{U r}{R}\right)^{-(\beta-2)}
+\frac{4\beta(\beta-2)\Phi}{L_{f,2}}K
&<\left(\frac{\Phi}{\varepsilon}\right)^{\frac{\beta-2}{\beta}},\nonumber\\
r&>\frac{R}{U}\Phi^{-1/\beta}
\left[\varepsilon^{-\frac{\beta-2}{\beta}}
-\frac{4\beta(\beta-2)\Phi^{2/\beta}}{L_{f,2}}K
\right]^{-\frac1{\beta-2}},\nonumber
\end{align}
So if we choose $r
=\frac{2R}{U}\Phi^{-1/\beta}
\left[\varepsilon^{-\frac{\beta-2}{\beta}}-C_{\mathrm{lb}}(\beta)K\right]^{-\frac1{\beta-2}}$, we can derive the lower bound of the memory complexity by the packing argument.
\begin{align}
M_{\mathcal{F}_\beta}(K,\varepsilon)&{\gtrsim}\left(\frac{R_{\Theta}}r\right)^{d_\Theta}\nonumber=\left(\frac{R_{\Theta}U}{2R}\right)^{d_\Theta}
\Phi^{d_\Theta/\beta}
\left[\varepsilon^{-\frac{\beta-2}{\beta}}-C_{\mathrm{lb}}(\beta)K\right]^{\frac{d_\Theta}{\beta-2}}.\nonumber
\end{align} A nonpositive bracket gives zero after $[\cdot]_+$, proving \eqref{lbthm3}.
\end{proof}
\section{Proof of Theorem \ref{thm2}}\label{pfthm2}
The full statement of Theorem \ref{thm2} is as follows.
\begin{thm}[Memory complexity for $\beta$-growth problems]\label{thm4}
Under Conditions~\ref{pc:convexity}--\ref{pc:fixed-feasible-set} and Assumption~\ref{a7}, suppose that $\beta>2$. Then the memory complexity required to achieve accuracy $\varepsilon$ under a fixed online budget $K$ satisfies the following upper and lower bounds. For the upper bound, we additionally assume that $\mathcal{G}_{\mathcal{D}}\in\mathscr{G}$, where $\mathscr{G}$ is an $L_{\mathcal G}$-Lipschitz function class, and that the training of $\mathcal{G}_{\mathcal D}$ satisfies the following two assumptions:
\paragraph{Sufficient training:}
\[
\sup_{m\in[M]}\bigl\{f(\mathcal G_{\mathcal D}(\theta_m);\theta_m)-f^\star(\theta_m)\bigr\}
\leq\inf_{\mathcal G\in\mathscr G}
\sup_{m\in[M]}\bigl\{f(\mathcal G(\theta_m);\theta_m)-f^\star(\theta_m)\bigr\}+\xi,
\, \xi\geq0.
\]
\paragraph{Sufficient representability:}
\[
\varepsilon_{\mathscr G}+\xi\leq o\left(
\left[\varepsilon^{-\frac{\beta-2}{\beta}}-C_\mathrm{ub}(\beta)K\right]_+^{-\frac{\beta }{\beta-2}}\bigwedge 1\right),
\]
where $\varepsilon_{\mathscr G}=\inf_{\mathcal G\in\mathscr G}
\sup_{\theta\in \Theta}[f(\mathcal G(\theta);\theta)-f^\star(\theta)]$. 

\textbf{(Upper bound).}
\begin{align}\label{betaub1}
M_{\mathcal{F}_\beta}(K,\varepsilon)
\leq
\mathcal{O}\!\left(
(L_{\Theta}R_{\Theta})^{d_\Theta}\left[
\left(\frac{1}{\varepsilon}\right)^{\frac{\beta-2}{\beta}}
- C_\mathrm{ub}(\beta) K
\right]_+^{\frac{\beta d_\Theta}{\beta-2}}\bigvee 1
\right).
\end{align}

\textbf{(Lower bound).}
If $0<\Phi(\beta)\le\bar{\Phi}(\beta)$, with $\bar{\Phi}(\beta):=\min\left\{\frac{L_{f,2}}{2\beta(\beta-1)(R_\mathcal{X}+R_\Theta)^{\beta-2}},\frac{L_{f,1}}{\beta (R_\mathcal{X}+R_\Theta)^{\beta-1}}\right\}$, then
\begin{align}\label{betalb1}
M_{\mathcal{F}_\beta}(K,\varepsilon)
\geq
\Omega\!\left((L_{\Theta}R_{\Theta})^{d_\Theta}
\left[
\left(\frac{1}{\varepsilon}\right)^{\frac{\beta-2}{\beta}}
- C_{\mathrm{lb}}(\beta) K
\right]_+^{\frac{d_\Theta}{\beta-2}}
\right),
\end{align}
where $[\cdot]_+ := \max\{\cdot,0\}$. The constants are
\[
C_{\mathrm{ub}}(\beta)
=
\frac{(\beta-2)\Phi(\beta)^{\frac{2}{\beta}}}
{16\beta L_{f,2}},\,
C_{\mathrm{lb}}(\beta)
=
\frac{4\beta(\beta-2)\Phi(\beta)^{2/\beta}}{L_{f,2}}.
\]
\end{thm}
\begin{proof}
The proof proceeds in two parts. First, we show that the NN predictor achieves the upper bound. Second, we establish a unified upper bound for a function class $\mathscr{G}$ whose members are $L_{\mathcal{G}}$-Lipschitz. 
The lower bound follows directly from the lower-bound statement of Theorem~\ref{thm3}, so we omit the proof. We also denote $\Phi:=\Phi(\beta)$ throughout this proof.

\myparagraph{Complexity upper bound of NN predictor.} First, we derive a PGD convergence lemma from Theorem~4.iii of \cite{frankel2015splitting}, which underpins our subsequent analysis of the accuracy after $K$ online iterations.
\begin{lem}
\citep{frankel2015splitting} Under the $\beta$-growth condition with $\beta\in (2,+\infty)$, if $f(\bx_0;\theta)-f^\star(\theta)\leq \left(\frac{\Phi(\beta)^{2/\beta}(\beta-2)}{16\beta L_{f,2}\left(2^{\frac{2-\beta}{2-2\beta}}-1\right)}\right)^{-\frac{\beta}{\beta-2}}$, then
\begin{align}
\min_{k\in[K]\cup\{0\}}f(\bx_k;\theta)-f^\star(\theta) \;\le\;
\left(\frac{(\beta-2)\Phi(\beta)^{2/\beta}}{16\beta L_{f,2}}K+(f(\bx_0;\theta)-f^\star(\theta))^{-\frac{\beta-2}{\beta}}\right)^{-\frac{\beta}{\beta-2}}.\label{klgua}
\end{align}
\label{lem2}
\end{lem}
\begin{proof}
In this proof, we adopt the notation of \cite{frankel2015splitting} for convenience. First, PGD satisfies
\[
f(\bx_{k+1};\theta)+\frac{L_{f,2}}2\|\bx_{k+1}-\bx_k\|_2^2
\leq f(\bx_k;\theta).
\]
The projection condition and the subdifferential formula give
\begin{align}
L_{f,2}(\bx_k-\bx_{k+1})-\nabla_\bx f(\bx_k;\theta)
&\in\mathcal N_{\mathcal X}(\bx_{k+1}),\label{subdiffeq1}\\
\partial_\bx\bigl(f(\bx_{k+1};\theta)+\mathbf1_{\mathcal X}(\bx_{k+1})\bigr)
&=\nabla_\bx f(\bx_{k+1};\theta)+\mathcal N_{\mathcal X}(\bx_{k+1}),\label{subdiffeq}
\end{align}
thus,
\[L_{f,2}(\bx_k-\bx_{k+1})+\nabla_\bx f(\bx_{k+1};\theta)-\nabla_\bx f(\bx_k;\theta)
\in\partial_\bx\bigl(f(\bx_{k+1};\theta)+\mathbf1_{\mathcal X}(\bx_{k+1})\bigr).\]
Consequently,
\begin{align*}
\left\|\partial_\bx\bigl(f(\bx_{k+1};\theta)+\mathbf1_{\mathcal X}(\bx_{k+1})\bigr)\right\|_{2-}
&\overset{(i)}{\leq}
\|L_{f,2}(\bx_k-\bx_{k+1})+\nabla_\bx f(\bx_{k+1};\theta)-\nabla_\bx f(\bx_k;\theta)\|_2\\
&\overset{(ii)}{\leq}L_{f,2}\|\bx_k-\bx_{k+1}\|_2
+\|\nabla_\bx f(\bx_{k+1};\theta)-\nabla_\bx f(\bx_k;\theta)\|_2\\
&\overset{(iii)}{\leq}2L_{f,2}\|\bx_k-\bx_{k+1}\|_2.
\end{align*}
Here, $(i)$ uses $\|\partial_\bx(\cdot)\|_{2-}:=\inf_{\bz\in\partial_\bx(\cdot)}\|\bz\|_2$, $(ii)$ is the triangle inequality, and $(iii)$ uses smoothness. The constants $\mathbf H_1$ and $\mathbf H_2$ in \cite{frankel2015splitting} are $L_{f,2}/2$ and $1/(2L_{f,2})$.

Assumption~\ref{a7} and Corollary~6.ii of \cite{bolte2017error} give the following relationship between $\beta$-growth and the Kurdyka--{\L}ojasiewicz (KL) condition:
\begin{align}
\operatorname{dist}_2\!\left(\bx,\arg\min_{\by\in\mathcal X}f(\by;\theta)\right)
&\leq\Phi^{-1/\beta}\bigl(f(\bx;\theta)-f^\star(\theta)\bigr)^{1/\beta},\label{subdiffineq1}\\
\frac{\Phi^{-1/\beta}}{\beta}
\bigl(f(\bx;\theta)-f^\star(\theta)\bigr)^{\frac1\beta-1}
\left\|\partial_\bx\bigl(f(\bx;\theta)+\mathbf1_{\mathcal X}(\bx)\bigr)\right\|_{2-}
&\overset{(iv)}{\geq}\frac1\beta,\label{subdiffineq2}
\end{align}
Here, $(iv)$ is the growth-to-KL implication in the cited corollary. Writing $\varphi(t)=\beta\Phi^{-1/\beta}t^{1/\beta}$, \eqref{subdiffineq2} becomes
\begin{align}
\varphi'\bigl(f(\bx;\theta)-f^\star(\theta)\bigr)
\left\|\partial_\bx\bigl(f(\bx;\theta)+\mathbf1_{\mathcal X}(\bx)\bigr)\right\|_{2-}
&\geq1.\nonumber
\end{align}
Substituting these constants into Theorem~4.iii of \cite{frankel2015splitting}, we obtain
\begin{align}
\frac{\bigl(f(\bx_K;\theta)-f^\star(\theta)\bigr)^{-\frac{\beta-2}{\beta}}}
{\Phi^{1/\beta}(\beta-2)}
&\overset{(v)}{\geq}\frac{\bigl(f(\bx_0;\theta)-f^\star(\theta)\bigr)^{-\frac{\beta-2}{\beta}}}
{\Phi^{1/\beta}(\beta-2)}\nonumber\\
&\quad+K\min\left\{\frac{\Phi^{1/\beta}}{16\beta L_{f,2}},
\frac{\left(2^{\frac{\beta-2}{2\beta-2}}-1\right)
\bigl(f(\bx_0;\theta)-f^\star(\theta)\bigr)^{-\frac{\beta-2}{\beta}}}
{\Phi^{1/\beta}(\beta-2)}\right\},\label{result1}\\
f(\bx_K;\theta)-f^\star(\theta)
&\overset{(vi)}{\leq}\left(
\frac{(\beta-2)\Phi^{2/\beta}}{16\beta L_{f,2}}K
+\bigl(f(\bx_0;\theta)-f^\star(\theta)\bigr)^{-\frac{\beta-2}{\beta}}
\right)^{-\frac{\beta}{\beta-2}}.\nonumber
\end{align}
Here, $(v)$ applies the cited theorem, and $(vi)$ uses the condition in Lemma~\ref{lem2} itself.
\begin{align*}f(\bx_0;\theta)-f^\star(\theta)
&\leq\left(
\frac{\Phi^{2/\beta}(\beta-2)}
{16\beta L_{f,2}\left(2^{\frac{\beta-2}{2\beta-2}}-1\right)}
\right)^{-\frac{\beta}{\beta-2}}\\
\frac{\Phi^{1/\beta}}{16\beta L_{f,2}}
&\leq\frac{\left(2^{\frac{\beta-2}{2\beta-2}}-1\right)
\bigl(f(\bx_0;\theta)-f^\star(\theta)\bigr)^{-\frac{\beta-2}{\beta}}}
{\Phi^{1/\beta}(\beta-2)}.
\end{align*}
This completes the proof of Lemma \ref{lem2}.
\end{proof}
By Lemma~\ref{lem3}, under the NN predictor, the initialization condition of Lemma \ref{lem2} that $f(\bx_0;\theta)-f^\star(\theta)$ should be smaller than a $\beta$-related threshold is ensured by
\begin{align}\label{barM}
M\gtrsim\overline M
:=\mathbb M_{\mathrm{cover}}\!\left(\Theta,\frac1{2L_\Theta}
\left(\frac{\Phi^{2/\beta}(\beta-2)}
{16\beta L_{f,2}\left(2^{\frac{\beta-2}{2\beta-2}}-1\right)}
\right)^{-\frac{\beta}{\beta-2}}\right).
\end{align}
$\mathbb M_{\mathrm{cover}}(\Theta,r)$ denotes the covering number of $\Theta$ with radius $r$. $\overline M$ enters the final complexity bound only as a constant factor. When $\varepsilon^{-(\beta-2)/\beta}-C_\mathrm{ub}(\beta)K>0$, from \eqref{klgua}, a sufficient condition for $\min_{k\in[K]\cup\{0\}}f(\bx_k;\theta)-f^\star(\theta)$ to be at most $\varepsilon$ is
\begin{align*}
C_\mathrm{ub}(\beta)K+\bigl(f(\bx_0;\theta)-f^\star(\theta)\bigr)^{-\frac{\beta-2}{\beta}}
&\geq\varepsilon^{-\frac{\beta-2}{\beta}},\\
f(\bx_0;\theta)-f^\star(\theta)
&\leq\left(\varepsilon^{-\frac{\beta-2}{\beta}}-C_\mathrm{ub}(\beta)K\right)^{-\frac{\beta}{\beta-2}},\\
f(\bx_0;\theta)-f^\star(\theta)
&\overset{(i)}{\leq}2L_\Theta\|\pi_{\mathcal D}(\theta)-\theta\|
\overset{(ii)}{\lesssim}2L_\Theta R_\Theta M^{-1/d_\Theta}\\
&\leq\left(\varepsilon^{-\frac{\beta-2}{\beta}}
-\frac{(\beta-2)\Phi^{2/\beta}}{16\beta L_{f,2}}K\right)^{-\frac{\beta}{\beta-2}},
\end{align*}
Here, $(i)$ uses Lemma~\ref{lem3}, and $(ii)$ uses the uniform grid. Thus, it suffices to set the memory to satisfy
\[M\gtrsim(2L_\Theta R_\Theta)^{d_\Theta}
\left(\varepsilon^{-\frac{\beta-2}{\beta}}
-\frac{(\beta-2)\Phi^{2/\beta}}{16\beta L_{f,2}}K\right)^{\frac{\beta d_\Theta}{\beta-2}}.\]
So,
\[M_{\mathcal{F}_\beta}(K,\varepsilon)
{\leq}\mathcal O\!\left((L_\Theta R_\Theta)^{d_\Theta}
\left[\varepsilon^{-\frac{\beta-2}{\beta}}-C_\mathrm{ub}(\beta)K\right]_+^{\frac{\beta d_\Theta}{\beta-2}}\bigvee 1\right).\]
\begin{rem}[Prerequisite on $\overline M$]
The covering construction requires $M\ge\overline M$. This threshold depends on the fixed class constants and $\beta$, but not on $K$ or $\varepsilon$; the displayed memory scaling applies above this threshold.
\end{rem}
\myparagraph{Complexity upper bound of $L_{\mathcal G}$-Lipschitz predictor.}
For $\theta,\theta'\in\Theta$ and $\mathcal G\in\mathscr G$,
\begin{align*}
&\left|\bigl(f(\mathcal G(\theta);\theta)-f^\star(\theta)\bigr)
-\bigl(f(\mathcal G(\theta');\theta')-f^\star(\theta')\bigr)\right|\\
\overset{(i)}{\leq}&L_{f,1}\|\mathcal G(\theta)-\mathcal G(\theta')\|
+L_\Theta\|\theta-\theta'\|+|f^\star(\theta)-f^\star(\theta')|\\
\overset{(ii)}{\leq}&(L_{f,1}L_{\mathcal G}+2L_\Theta)\|\theta-\theta'\|.
\end{align*}
Here, $(i)$ uses Condition~\ref{pc:regularity}, and $(ii)$ uses $L_{\mathcal G}$ and Lemma~\ref{lem4}.
Suppose $\Theta_M$ is sampled via Algorithm \ref{alg:data_collector} with sufficiently small covering distance $r$. Then
\begin{align*}\sup_{\theta\in \Theta}\bigl\{f(\mathcal G_{\mathcal D}(\theta);\theta)-f^\star(\theta)\bigr\}&\leq \sup_{m\in[M]}\bigl\{f(\mathcal G_{\mathcal D}(\theta_m);\theta_m)-f^\star(\theta_m)\bigr\}+(L_{f,1}L_{\mathcal G}+2L_{\Theta})r\\&\leq \inf_{\mathcal G\in\mathscr{G}}\sup_{m\in[M]}\bigl\{f(\mathcal G(\theta_m);\theta_m)-f^\star(\theta_m)\bigr\}+\xi+(L_{f,1}L_{\mathcal G}+2L_{\Theta})r\\&\leq \inf_{\mathcal G\in\mathscr{G}}\sup_{\theta\in \Theta}\bigl\{f(\mathcal G(\theta);\theta)-f^\star(\theta)\bigr\}+\xi+(L_{f,1}L_{\mathcal G}+2L_{\Theta})r\\&\leq \varepsilon_{\mathscr G}+\xi+(L_{f,1}L_{\mathcal G}+2L_{\Theta})r.\end{align*}
Since $r\sim R_\Theta\left(\frac{1}M\right)^{1/d_\Theta}$, Lemma \ref{lem2} gives the following sufficient condition on the memory size $M$ for ensuring $\min_{k\in[K]\cup\{0\}}f(\bx_k;\theta)-f^\star(\theta)<\varepsilon$:
\begin{align*}\varepsilon_{\mathscr G}+\xi+(L_{f,1}L_{\mathcal G}+2L_{\Theta})R_\Theta\left(\frac{1}M\right)^{1/d_\Theta}&<\left[\varepsilon^{-\frac{\beta-2}{\beta}}-C_\mathrm{ub}(\beta)K\right]_+^{-\frac{\beta}{\beta-2}}\\M&\gtrsim \left(\frac{(L_{\mathcal G}L_{f,1}+2L_\Theta)R_\Theta}{\left[\varepsilon^{-\frac{\beta-2}{\beta}}-C_\mathrm{ub}(\beta)K\right]_+^{-\frac{\beta}{\beta-2}}-\varepsilon_{\mathscr G}-\xi}\right)^{d_\Theta}.\end{align*}
Similar to \eqref{barM}, under the $L_{\mathcal G}$-predictor, the initialization condition of Lemma \ref{lem2} that $f(\bx_0;\theta)-f^\star(\theta)$ should be smaller than a $\beta$-related threshold is ensured by
\[
M\gtrsim\overline M_{\mathcal G}
:=\mathbb M_{\mathrm{cover}}\!\left(\Theta,\frac1{L_{f,1}L_{\mathcal G}+2L_\Theta}
\left[\left(\frac{\Phi^{2/\beta}(\beta-2)}
{16\beta L_{f,2}\left(2^{\frac{\beta-2}{2\beta-2}}-1\right)}
\right)^{-\frac{\beta}{\beta-2}}-\xi-\varepsilon_\mathscr{G}\right]\right).
\]
$\overline M_{\mathcal G}$ also enters the final complexity bound only as a constant factor.

Thus, the memory complexity is bounded above by
\[M_{\mathcal{F}_\beta}(K,\varepsilon)
{\leq}\mathcal O\!\left((L_\Theta R_\Theta)^{d_\Theta}
\left[\varepsilon^{-\frac{\beta-2}{\beta}}-C_\mathrm{ub}(\beta)K\right]_+^{\frac{\beta d_\Theta}{\beta-2}}\bigvee 1\right).\]
\end{proof}
\section{Limit behavior as $\beta \to 2^+$}\label{pfprop1}
The third insight in Section \ref{gconvex} can be expressed as the proposition below.
\begin{prop}[Limit behavior as $\beta \to 2^+$]\label{prop:beta_to_2}
Under the same assumptions as in Theorem~\ref{thm2}, fix $K$ and
$\varepsilon>0$, and further assume $\Phi(\beta)\overset{\beta\to 2^+}\to\Phi_0$. As $\beta\downarrow2$, the upper- and lower-bound
expressions have the following limits.

\textbf{(Upper bound).}  If $\Phi_0 \in \left( 0,16L_{f,2}\log 2\right)$, then
\begin{align*}
M_{\mathcal F_\beta}(K,\varepsilon)&\leq
\mathcal{O}\!\left(
\left(
\frac{L_{\Theta}R_{\Theta}}{\varepsilon}
\exp\!\left(-\frac{\Phi_0 K}{16L_{f,2}}\right)
\right)^{d_\Theta}\bigvee 1
\right).
\end{align*}\textbf{(Lower bound).} If $0<\Phi(\beta)\le\bar{\Phi}(\beta)$ for all $\beta>2$ sufficiently close to $2$, then
\begin{align*}
M_{\mathcal F_\beta}(K,\varepsilon)&\geq\Omega\!\left(
\left(
\frac{L_\Theta R_\Theta}{\sqrt{\varepsilon}}
\exp\!\left(
-\frac{8\Phi_0K}{L_{f,2}}
\right)
\right)^{d_\Theta}
\right).
\end{align*}
\end{prop}
\begin{proof}
By Theorem~\ref{thm4},
\begin{align}
M_{\mathcal F_\beta}(K,\varepsilon)
&\leq\mathcal O\!\left((L_\Theta R_\Theta)^{d_\Theta}
\left[\varepsilon^{-\frac{\beta-2}{\beta}}-C_\mathrm{ub}(\beta)K\right]_+^{\frac{\beta d_\Theta}{\beta-2}}\bigvee 1\right),\label{betaub}\\
M_{\mathcal F_\beta}(K,\varepsilon)
&\geq\Omega\!\left((L_\Theta R_\Theta)^{d_\Theta}
\left[\varepsilon^{-\frac{\beta-2}{\beta}}-C_\mathrm{lb}(\beta)K\right]_+^{\frac{d_\Theta}{\beta-2}}\right).\label{betalb}
\end{align}
The lower bound assumes $0<\Phi(\beta)\leq\bar{\Phi}(\beta)$ in a right neighborhood of $2$.

\textbf{(Upper bound).} For fixed $K,\varepsilon$, by Taylor expansion, we obtain,
\begin{align}\label{Taylor1}\varepsilon^{-\frac{\beta-2}{\beta}}
=1+\frac{\beta-2}{2}\log\frac1\varepsilon+o(\beta-2).\end{align}
And if $\lim_{\beta\to2^+}\Phi(\beta)=\Phi_0$,
\begin{align}\label{Cublim}C_\mathrm{ub}(\beta)=\frac{(\beta-2)\Phi(\beta)^{2/\beta}}{16\beta L_{f,2}}
=\frac{(\beta-2)\Phi_0}{32L_{f,2}}+o(\beta-2),\,\beta\to2^+,\end{align}
where $\lim_{\beta\to2^+}\Phi(\beta)=\Phi_0$ is compatible with the admissibility condition $\Phi(\beta)\leq\bar\Phi(\beta)$ for $\beta$ sufficiently close to $2$, since $\bar\Phi(\beta)\to\min\left\{\frac{L_{f,2}}{4},
\frac{L_{f,1}}{2(R_{\mathcal X}+R_\Theta)}\right\}$. So we have,
\begin{align*}
\lim_{\beta\downarrow2}(L_\Theta R_\Theta)^{d_\Theta}
\left[\varepsilon^{-\frac{\beta-2}{\beta}}-C_\mathrm{ub}(\beta)K\right]_+^{\frac{\beta d_\Theta}{\beta-2}}
&\overset{(i)}{=}(L_\Theta R_\Theta)^{d_\Theta}
\lim_{\beta\downarrow2}
\left[1+(\beta-2)\left(\frac12\log\frac1\varepsilon
-\frac{\Phi_0 K}{32L_{f,2}}\right)+o(\beta-2)\right]_+^{\frac{\beta d_\Theta}{\beta-2}}\\
&\overset{(ii)}{=}(L_\Theta R_\Theta)^{d_\Theta}
\exp\left(d_\Theta\log\frac1\varepsilon-\frac{d_\Theta\Phi_0 K}{16L_{f,2}}\right)\\
&\overset{(iii)}{=}
\left(\frac{L_\Theta R_\Theta}{\varepsilon}
\exp\left(-\frac{\Phi_0 K}{16L_{f,2}}\right)\right)^{d_\Theta}.
\end{align*}
Here, $(i)$ substitutes the Taylor expansions \eqref{Taylor1}, $(ii)$ uses
$\lim_{t\to0}(1+ct+o(t))^{1/t}=e^c$, and $(iii)$ rearranges the exponential.

\textbf{(Lower bound).} From the constant $C_{\mathrm{lb}}(\beta)$ in Theorem~\ref{thm4}, similar to \eqref{Cublim}, if $\lim_{\beta\to2^+}\Phi(\beta)=\Phi_0$, we have,
\[C_{\mathrm{lb}}(\beta)=\frac{4\beta(\beta-2)\Phi(\beta)^{2/\beta}}{L_{f,2}}
=\frac{8\Phi_0}{L_{f,2}}(\beta-2)+o(\beta-2).\]
Thus,
\begin{align*}&\lim_{\beta\downarrow2}(L_\Theta R_\Theta)^{d_\Theta}
\left[\varepsilon^{-\frac{\beta-2}{\beta}}-C_{\mathrm{lb}}(\beta)K\right]_+^{\frac{d_\Theta}{\beta-2}}\\\overset{(iv)}{=}&
(L_\Theta R_\Theta)^{d_\Theta}
\lim_{\beta\downarrow2}
\left[1+(\beta-2)\left(\frac12\log\frac1\varepsilon
-\frac{8\Phi_0K}{L_{f,2}}\right)+o(\beta-2)\right]_+^{\frac{d_\Theta}{\beta-2}}\\
\overset{(v)}{=}&
(L_\Theta R_\Theta)^{d_\Theta}\varepsilon^{-d_\Theta/2}
\exp\left(-\frac{8d_\Theta\Phi_0K}{L_{f,2}}\right)\\
\overset{(vi)}{=}&
\left(\frac{L_\Theta R_\Theta}{\sqrt{\varepsilon}}
\exp\left(-\frac{8\Phi_0K}{L_{f,2}}\right)\right)^{d_\Theta}.
\end{align*}
Here, $(iv)$ substitutes the expansions \ref{Taylor1}, $(v)$ uses the exponential limit, and $(vi)$ collects the prefactors.

Moreover, the upper bound of Theorem \ref{thm4} should satisfy the initialization threshold in Lemma~\ref{lem2}, i.e.
\[M\gtrsim\overline M
=\mathbb M_{\mathrm{cover}}\!\left(\Theta,\frac1{2L_\Theta}
\left(\frac{\Phi(\beta)^{2/\beta}(\beta-2)}
{16\beta L_{f,2}\left(2^{\frac{\beta-2}{2\beta-2}}-1\right)}
\right)^{-\frac{\beta}{\beta-2}}\right),\]
As a consequence, the limit of $\overline{M}$ when $\beta\to 2^+$ has the following two cases depends on $\Phi_0$,
\begin{align*}
\lim_{\beta\downarrow2}\frac1{2L_\Theta}
\left(\frac{\Phi(\beta)^{2/\beta}(\beta-2)}
{16\beta L_{f,2}\left(2^{\frac{\beta-2}{2\beta-2}}-1\right)}
\right)^{-\frac{\beta}{\beta-2}}
&=
\begin{cases}
+\infty,&0<\Phi_0<16L_{f,2}\log2,\\
0,&\Phi_0>16L_{f,2}\log2.
\end{cases}
\end{align*}
Thus $\overline M\to1$ in the first case, while $\overline M\to+\infty$ in the second. The stated upper-bound limit applies in the first case.
\end{proof}
\section{Proof of Corollary \ref{coro1}}\label{pfcoro1}
We consider the NN predictor for the upper bound of Theorem~\ref{thm1}. For $\alpha\in(0,1)$ and $\bx_0=\bx^\star(\pi_{\mathcal D}(\theta))$,
\begin{align*}
\min_{k\in[K]\cup\{0\}}f(\bx_k;\theta)-f^\star(\theta)
&\overset{(i)}{\leq}\rho^K\bigl(f(\bx_0;\theta)-f^\star(\theta)\bigr)\\
&\overset{(ii)}{\leq}2\rho^KL_\Theta\|\pi_{\mathcal D}(\theta)-\theta\|\\
&\overset{(iii)}{\lesssim}2\rho^KL_\Theta R_\Theta M^{-1/d_\Theta}
\lesssim(\alpha\rho)^K,
\end{align*}
Here, $(i)$ is linear convergence, $(ii)$ uses Lemma~\ref{lem3}, and $(iii)$ uses the uniform grid. Thus,
\[M\gtrsim\left(2R_\Theta L_\Theta\alpha^{-K}\right)^{d_\Theta}\Rightarrow
M_{\alpha,\mathcal F_\mu}(K)\leq\mathcal O\!\left(\left(R_\Theta L_\Theta(1/\alpha)^K\right)^{d_\Theta}\right).\]
\section{Proof of Corollary \ref{coro3}}\label{pfcoro3}
We also organize this proof into two parts: the NN predictor and the class of $L_\mathcal{G}$-Lipschitz predictors.
\paragraph{NN predictor.} Fix $\beta>2$ and $\alpha\in(0,1)$. By Lemma~\ref{lem3} and the uniform grid constructed by Algorithm \ref{alg:data_collector}, since the convergence rate without acceleration is $\mathcal{O}\left(K^{-\frac{\beta}{\beta-2}}\right)$, it is sufficient to choose the memory size $M$ large enough such that,
\begin{align}\label{acc2}
f(\bx_0;\theta)-f^\star(\theta)
&\leq2L_\Theta\|\pi_{\mathcal D}(\theta)-\theta\|
\lesssim2L_\Theta R_\Theta M^{-1/d_\Theta}
\lesssim K^{-\frac{\beta}{\alpha(\beta-2)}}.
\end{align}
This is because if we substitute the initial optimality gap described in \eqref{acc2} into the convergence lemma (\eqref{klgua}, Lemma \ref{lem2}), we have,
\begin{equation}
\begin{aligned}\label{acc3}
\min_{k\in[K]\cup\{0\}}f(\bx_k;\theta)-f^\star(\theta)
&\overset{(i)}{\leq}\left(
\frac{(\beta-2)\Phi(\beta)^{2/\beta}}{16\beta L_{f,2}}K
+\bigl(f(\bx_0;\theta)-f^\star(\theta)\bigr)^{-\frac{\beta-2}{\beta}}
\right)^{-\frac{\beta}{\beta-2}}\\
&\overset{(ii)}{\lesssim}
\left(\frac{(\beta-2)\Phi(\beta)^{2/\beta}}{16\beta L_{f,2}}K+K^{1/\alpha}\right)^{-\frac{\beta}{\beta-2}}\\
&\overset{(iii)}{=}\mathcal O\!\left(K^{-\frac{\beta}{\alpha(\beta-2)}}\right).
\end{aligned}
\end{equation}
Here, $(i)$ uses Lemma~\ref{lem2}, $(ii)$ substitutes the initial-gap bound, and $(iii)$ uses $K^{1/\alpha}\gg K$ for $\alpha\in(0,1)$. So,
\[M_{\alpha,\mathcal F_\beta}(K)\leq\mathcal O\!\left(
\left(R_\Theta L_\Theta K^{\frac{\beta}{\alpha(\beta-2)}}\right)^{d_\Theta}\right).\]
\paragraph{$L_\mathcal{G}$-Lipschitz predictor class.} Similarly, to ensure the $\alpha$-acceleration \eqref{acc3}, according to the proof of Theorem \ref{thm4}, initial optimality gap $f(\mathcal{G}_\mathcal{D}(\theta);\theta)-f^\star(\theta)$ could be bounded as follows,
\begin{align}\label{inibd}f(\mathcal{G}_\mathcal{D}(\theta);\theta)-f^\star(\theta)\leq \varepsilon_\mathscr{G}+\xi+(L_{f,1}L_\mathcal{G}+2L_\Theta)R_\Theta M^{-1/d_\Theta}\lesssim K^{-\frac{\beta}{\alpha(\beta-2)}},\end{align}
where both $\varepsilon_\mathscr{G}$ and $\xi$ are defined in Theorem \ref{thm4}. So, if $K^{-\frac{\beta}{\alpha(\beta-2)}}\gg \varepsilon_\mathscr{G}+\xi$, then
\[M_{\alpha,\mathcal F_\beta}(K)\leq\mathcal O\!\left(
\left(R_\Theta L_\Theta K^{\frac{\beta}{\alpha(\beta-2)}}\right)^{d_\Theta}\right).\]
Thus the claim under both two types of predictors are proved. 
\section{How to derive the convergence guarantee of $\beta$-growth from \cite{li2018calculus}}\label{beta-growth-convergence}
For the augmented convex function $f(\bx;\theta)+\mathbf1_{\mathcal X}(\bx)$, Corollary~6 of \cite{bolte2017error} and the KL convergence bound in \cite{li2018calculus} give
\begin{align*}
f(\bx;\theta)-f^\star(\theta)
&\geq\Phi(\beta)\operatorname{dist}_2^\beta\!\left(\bx,\arg\min_{\by\in\mathcal X}f(\by;\theta)\right),\\
\left\|\partial_\bx\bigl(f(\bx;\theta)+\mathbf1_{\mathcal X}(\bx)\bigr)\right\|_{2-}
&\overset{(i)}{\geq}\Phi(\beta)^{1/\beta}\bigl(f(\bx;\theta)-f^\star(\theta)\bigr)^{1-1/\beta},\\
\min_{k\in[K]\cup\{0\}}f(\bx_k;\theta)-f^\star(\theta)
&\overset{(ii)}{=}\mathcal O\!\left(K^{-\frac{1}{2(1-1/\beta)-1}}\right)
=\mathcal O\!\left(K^{-\frac{\beta}{\beta-2}}\right),\qquad\beta>2.
\end{align*}
Here, $(i)$ is the growth-to-KL implication, and $(ii)$ uses the sublinear KL bound with exponent $1-1/\beta$.
\section{Tikhonov regression \& Mojuco deep reinforcement learning}\label{fullexperiment1}
The matrix $A$ used for Tikhonov regression, rounded to two decimal places, is
\setcounter{MaxMatrixCols}{12}
{\small{\[
A =
\begin{bmatrix}
-0.10 & -0.02 &  0.14 &  0.04 & -0.22 &  0.54 &  0.29 &  0.38 &  0.42 & -0.27 &  0.33 & -0.20 \\
 0.33 & -0.37 &  0.13 &  0.27 & -0.04 &  0.16 & -0.13 & -0.12 &  0.36 &  0.53 & -0.03 &  0.05 \\
-0.25 & -0.22 & -0.17 &  0.35 & -0.14 &  0.01 & -0.04 &  0.20 & -0.06 & -0.13 & -0.05 &  0.54 \\
-0.16 &  0.23 & -0.01 & -0.22 & -0.19 & -0.05 & -0.16 & -0.01 &  0.42 &  0.02 & -0.33 &  0.13 \\
-0.28 &  0.10 &  0.19 &  0.11 & -0.26 &  0.05 & -0.23 & -0.13 & -0.15 &  0.14 &  0.16 & -0.11 \\
-0.14 & -0.22 &  0.18 & -0.02 &  0.17 & -0.05 & -0.06 & -0.22 &  0.13 & -0.22 &  0.03 &  0.00
\end{bmatrix}.
\]}}
The parameter of Tikhonov regression is defined on the Euclidean balls $\Theta = \mathbb{B}_2(0, R_\Theta) \subset \mathbb{R}^{6}$ and $\mathcal{X} = \mathbb{B}_2(0, R_\mathcal{X}) \subset \mathbb{R}^{12}$, with $R_\Theta = 1$, $R_\mathcal{X} = 1.5$, $\lambda = 0.3$, and $\beta \in \{2, 4, 6\}$. Setting $\beta = 2$ recovers standard ridge regression --- the strongly convex case of Theorem~\ref{thm1} --- while $\beta > 2$ yields a $\beta$-growth instance covered by Theorem~\ref{thm2}. The design matrix $A \in \mathbb{R}^{6 \times 12}$ is constructed via $A = U\Sigma V^\top$ with $U = I_6$, fixed singular values $(1, 0.9, 0.8, 0.7, 0.6, 0.5)$, and $V \in \mathbb{R}^{12 \times 12}$ a random orthogonal matrix; this fixes the spectrum (and hence all structural drivers) while randomizing the geometry of the problem. The construction yields closed-form expressions for $L_\Theta$, $L_{f,2}$, $\mu$, $\Phi$ in $\Sigma$, $\lambda$, $R_\Theta$, $R_\mathcal{X}$ --- for instance, in the ridge case, $L_{f,2} = \sigma_{\max}^2(A) + \lambda = 1.3$ and $\mu = \lambda = 0.3$. 

\paragraph{Strongly convex hard-family experiment.}
To test the memory exponent in Theorem~\ref{thm1}, we use
a ten-scale family based on the lower-bound construction
in Appendix~\ref{appendix1}. We set
\[ d_\Theta=d_{\mathcal X}=6,\quad
\mathcal X=\mathbb B_2(0,2),\quad
\Theta=[-1/\sqrt{6},1/\sqrt{6}]^6,
\]
so that $R_{\mathcal X}=2$ and $R_\Theta=1$, and choose
$(\mu,L_{f,2},L_\Theta,c_q)=(1,2,20,5)$.
As in Appendix~C, define
\[
a=\left(
\frac{L_\Theta}
{c_q((L_{f,2}-\mu)^{-1}+\mu^{-1})\sqrt{d_\Theta}}
\right)^{1/2},
\quad
b=\frac{a}{L_{f,2}-\mu},
\quad
U=b+\frac{a}{\mu}.
\]
These choices give $a=b\approx0.904$, $U\approx1.807$,
and $\rho=(1-\mu/L_{f,2})^2=1/4$. For the periodic variant, define the smooth transition
\[
\phi(t)=
\begin{cases}
0, & t\le0,\\
\dfrac{e^{-1/t}}{e^{-1/t}+e^{-1/(1-t)}},
   & 0<t<1,\\
1, & t\ge1.
\end{cases}
\]
Writing $\tau=s\bmod4$, let
\[
\widetilde q(s)=
\begin{cases}
U, & 0\le\tau\le1,\\
U[1-2\phi(\tau-1)], & 1<\tau<2,\\
-U, & 2\le\tau\le3,\\
-U[1-2\phi(\tau-3)], & 3<\tau<4.
\end{cases}
\]
Thus, $\widetilde q$ smoothly alternates between
unit-length plateaus at $\pm U$.
We use ten logarithmically spaced scales
$r_i=0.025\,4^{(i-1)/9}$, $i\in[10]$. For each scale $r_i$ and memory size $M$, the dataset
$\mathcal D_{i,M}$ stores exact optimal solutions.
The NN predictor $\mathcal G_{\mathcal D_{i,M}}$
provides the initial point, followed by $K$ PGD steps
with step size $1/L_{f,2}$.
On a probe set $\Theta_{\mathrm{probe}}$ containing
$163{,}916$ parameters, we compute
\[
\widehat\varepsilon_i(M)
=
\max_{\theta\in\Theta_{\mathrm{probe}}}
\min_{k\in\{0,\ldots,K\}}
\bigl[f_{r_i}(x_k;\theta)-f_{r_i}^\star(\theta)\bigr].
\]
The table reports $1/\widehat\varepsilon_i(M)$ and the
envelope $E(M)=1/\max_{i\in[10]}\widehat\varepsilon_i(M)$.

\paragraph{MuJoCo deep reinforcement learning} 
We use the SAC implementation in Stable-Baselines3, following the
MuJoCo configuration provided by RL Baselines3 Zoo.\footnote{
\url{https://github.com/DLR-RM/rl-baselines3-zoo/blob/master/hyperparams/sac.yml}}
The actor and each of the two critics use two hidden layers of
256 units with ReLU activations. We use Adam with a learning rate
of $3\times10^{-4}$, a batch size of 256, a replay-buffer capacity
of $10^6$, a discount factor of $0.99$, and a target-network
soft-update coefficient of $0.005$. The entropy coefficient is
learned automatically. Training begins after 10,000 environment
steps, with one gradient update per subsequent environment step.

\section{IMDB age prediction}\label{appIMDB}
We use the cropped WIKI subset of IMDB-WIKI, retaining 38,554 images after cleaning and restricting each identity to one photograph year. A fixed identity-disjoint split contains 26,998 training, 5,767 validation, and 5,789 test images. Each photograph year defines a task. Of 63 eligible years, 47 are source-memory training candidate years, four are task-validation years, and 12 are task-test years. All reserved (validation + test) years are excluded from offline training, checkpoint selection, and age-normalization statistics. Global training also includes 13 non-reserved years below the task-eligibility thresholds. A photograph year is considered an eligible task only if it contains at least 50 training, 10 validation, and 10 test images. For each target task (year), training images provide the dataset for online refinement, while test images provide independent queries for evaluation. 

All numerical experiments described in Appendices J, K, and L were run on a cluster equipped with eight NVIDIA L40S GPUs.

\begin{figure}[htbp]
    \centering
    \includegraphics[width=0.45\linewidth]{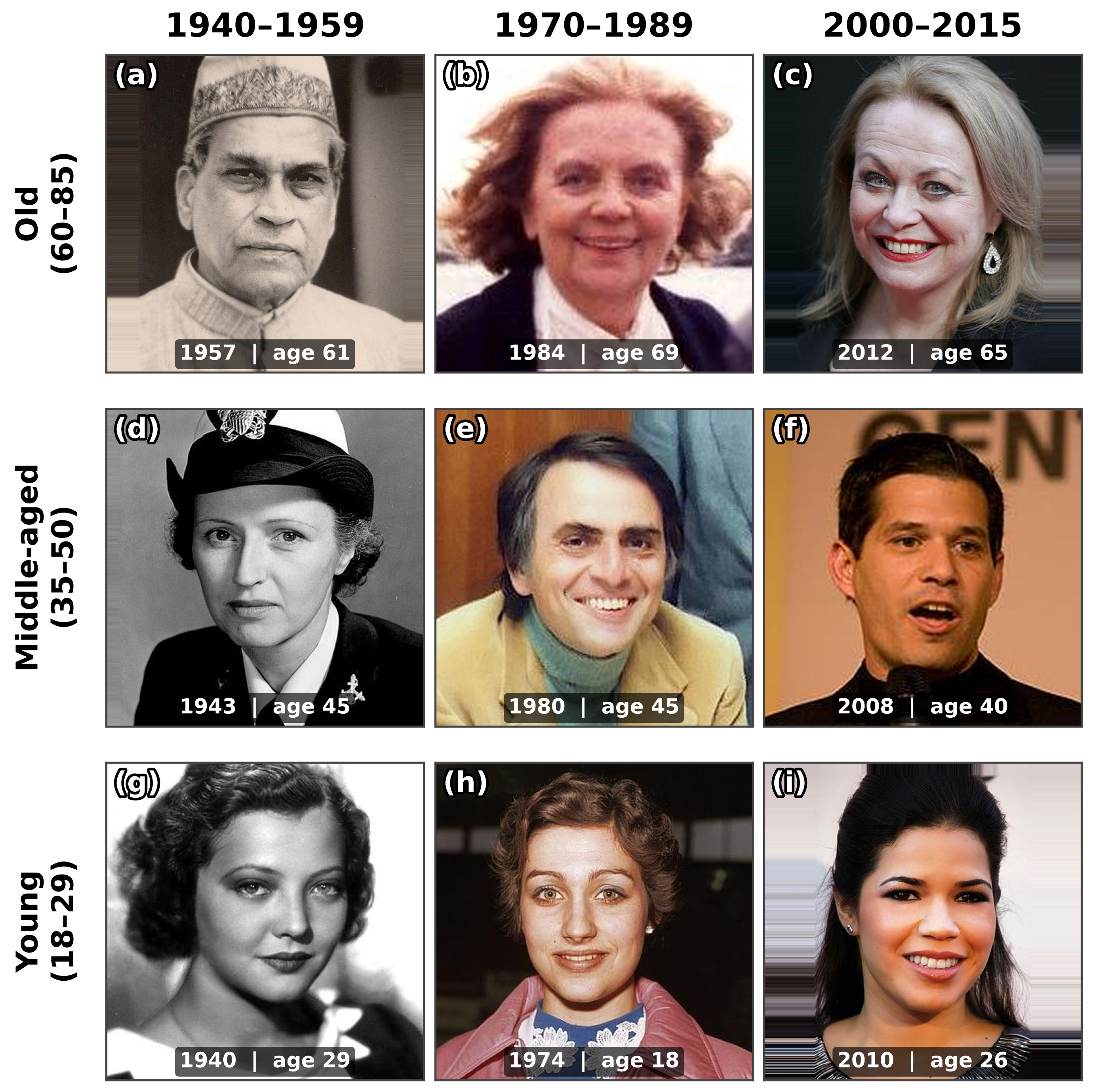}
    \caption{Task examples for IMDB age prediction.}
    \label{fig:face}
\end{figure}
We initialize ResNet-50 with ImageNet-1K V2 weights and a scalar regression head, using \(224\times224\) inputs. Global training updates all parameters with learning rate $10^{-4}$; source-year specialization of memorized checkpoints and online adaptation update only \texttt{layer4.2} and \texttt{fc} with learning rate $10^{-3}$, with the parameters of other layers frozen. All three stages use Huber loss with \(\delta=1\) on standardized ages and SGD with momentum \(0.9\), weight decay \(10^{-4}\), and gradient clipping at \(5\). Global and source-year training use batch sizes of 128/64 and budgets of 5,000/1,000 updates, with cosine learning-rate decay and validation-based checkpoint selection. All training stages apply data augmentation techniques, including horizontal flips, mild affine and color perturbations, grayscale conversion, and random erasing; query evaluation uses no stochastic augmentation.

For \(M\in\{1,\ldots,8\}\), memory banks are nested prefixes of the fixed source-year ordering \((1977,2015,1940,1990,1951,1962,1982,2004)\). Retrieval selects the nearest stored year, breaking ties toward the earlier year. For each target task, online refinement uses constant learning rates and batches of 32 support images sampled with replacement, evaluating every integer \(K\in\{0,\ldots,100\}\). 

Results in Figure~\ref{fig:memory-computation}(c) use 30 seeds, with fixed data partitions. Within each seed, test MAE is averaged equally across the 12 target years to obtain \(\mathrm{MAE}(M,K)\). Required computation is the first crossing \(\min\{K:\mathrm{MAE}(M,K)\leq\varepsilon\}\), for \(\varepsilon\in\{9.8,9.6,9.4\}\) years. Curves and shading show the mean and one-standard-deviation intervals across seeds.
\section{Wildfire spreading experiment}\label{appfire}
\begin{figure}[htbp]
    \centering
    \includegraphics[width=0.45\linewidth]{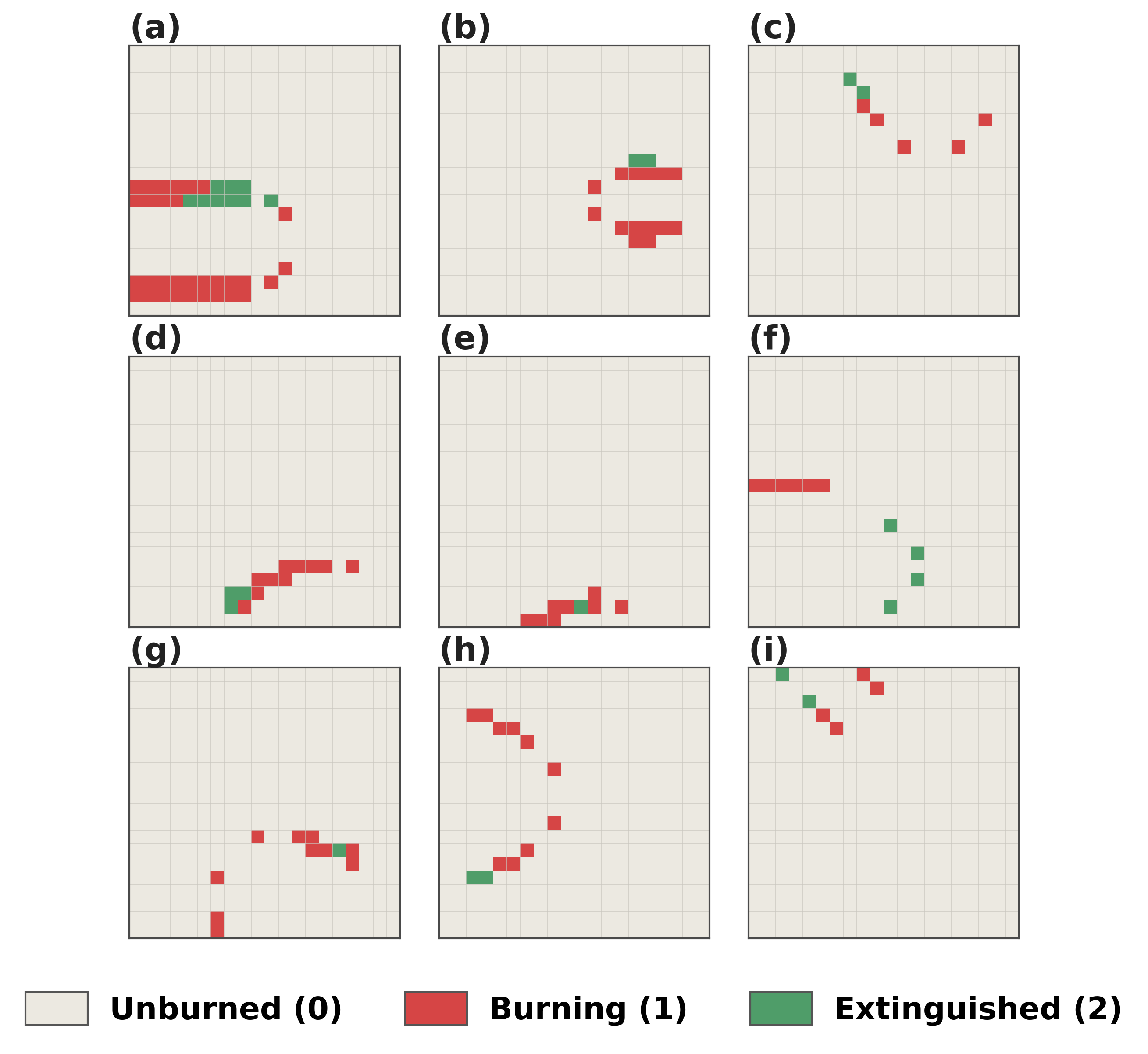}
    \caption{Task examples for wildfire spreading.}
    \label{fig:firemap}
\end{figure}
We reuse Firefighter-DResNet on the same dataset of 1,120 $20\times20$ fire-map
transitions used in \cite{cheng2026wildfire}. Firefighter-DResNet is lightweight, with channel widths $(16,32,64,32,16)$ and only 107,107 trainable parameters, corresponding to approximately $0.43$ MB of FP32 weights. It
preserves the $20\times20$ grid throughout the network and directly
outputs a next-step burning logit for every cell. Tasks are defined by $\theta=(v_x,v_y,g)$, where
$(v_x,v_y)$ is the mean displacement from nearest current-burning
cells to newly burning cells, and $g$ counts newly burning cells.

We partition each task-descriptor coordinate into five quantile bins, forming up to $5^3=125$ task bins. Bins containing fewer than 32 samples are merged with their nearest neighboring bins, leaving 35 tasks in total. We designate three as target tasks for online adaptation and the remaining 32 as candidate source tasks for the memorized checkpoint training. Each source task uses 24 training and 8 validation samples, while each target task uses 8 adaptation, 8 validation, and 16 evaluation samples.

\begin{figure}[htbp]
    \centering
    \includegraphics[width=0.65\linewidth]{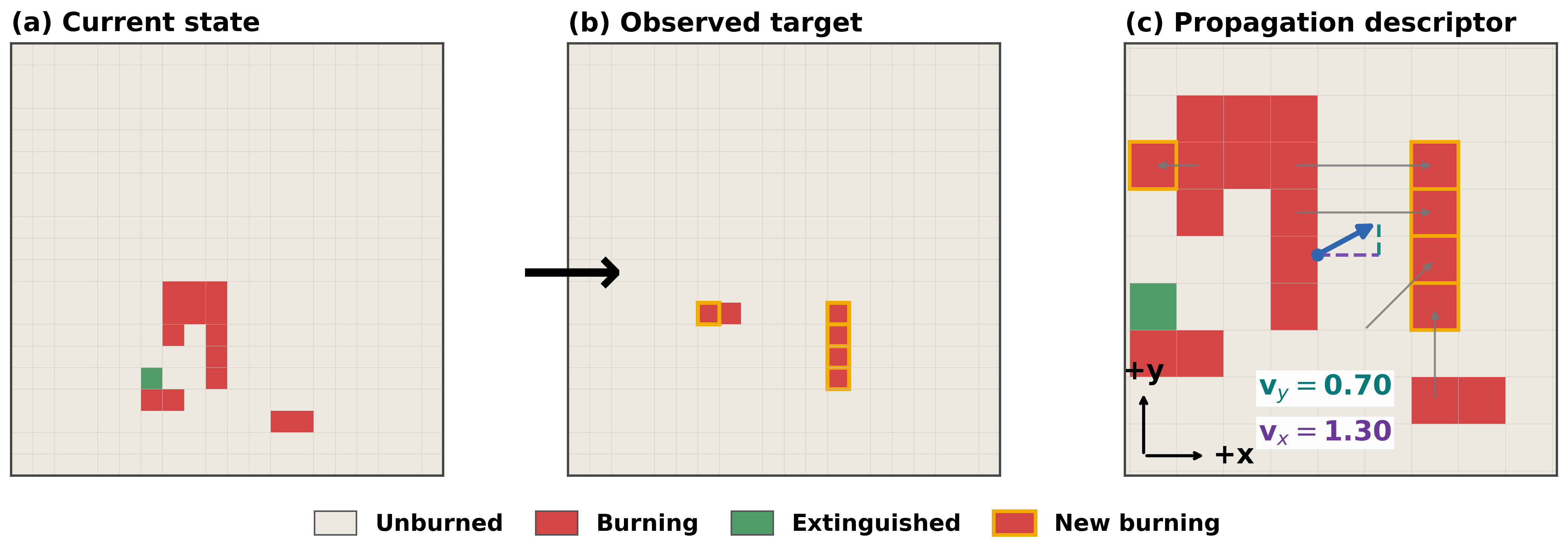}
    \caption{Task descriptions of $\theta=(v_x,v_y,g)$. 
The observed target is the fire spread outcome at the next time step. Yellow-edged cells indicate newly ignited locations. Existing fire cells may (i) continue burning, (ii) be extinguished by drones, (iii) extinguish naturally, or (iv) spread to neighboring cells, creating new burning cells.}
    \label{fig:firetask}
\end{figure}
We use 30 random seeds, with all source models sharing the same initialization within each seed. Training uses Adam with learning rate $10^{-3}$, weight decay $10^{-4}$, and batch size eight. We use weighted binary cross-entropy with a positive-class weight of 10 to mitigate the imbalance between abundant unburned cells and scarce burning cells.

We exclude target tasks and construct a fixed ordering of candidate source tasks. Starting with one source task, we repeatedly add the candidate whose distance to its nearest selected task is largest. Each memory bank stores the checkpoints of the first $M$ tasks, making the banks nested. For each target task, we retrieve the nearest checkpoint using $(v_x,v_y,g)$ estimated from its data. Across memory sizes, online fine-tuning uses the same Adam optimizer.

Figure~\ref{fig:memory-computation}(d) displays $M=1,\ldots,18$ and uses
$\mathcal{K}=\{0,1,5,10,20,40,60,100\}$.
For each seed and target, $I^\star$ is the best validation IoU over
all $M=1,\ldots,32$ and all $K\in\mathcal{K}$ for each target task. The validation IoU is computed on the validation set for each of the three target tasks. Curves average three targets
and 30 seeds; shading denotes one-standard-deviation intervals. As in IMDB age prediction, we record, for each memory size $M$, the first evaluated online step $K$ at which the IoU reaches the specified threshold.
\begin{rem}[Oracle in $(v_x,v_y,g)$]
In real fire scenarios, $(v_x,v_y,g)$ characterize the fire spread direction and intensity and can be estimated from terrain and wind conditions. In our experiments, these descriptors are assumed known for the three target tasks and used for NN retrieval.
\end{rem}
\newpage

\end{document}